\documentclass{article}
\PassOptionsToPackage{numbers,sort&compress}{natbib}
\ifdefined\ReviewVersion
  \usepackage[main]{neurips_2026}
\else
  \usepackage[preprint]{neurips_2026}
\fi
\usepackage[utf8]{inputenc}
\usepackage[T1]{fontenc}
\usepackage{amsmath,amssymb,amsfonts}
\usepackage{graphicx,booktabs,tabularx,longtable,array,needspace,afterpage}
\usepackage{microtype,xcolor,url,hyperref,xspace}
\usepackage{colortbl,multirow,wrapfig}
\usepackage{listings}
\usepackage[breakable, skins, listings]{tcolorbox}
\definecolor{promptbg}{HTML}{F1F5FA}
\definecolor{promptfg}{HTML}{7FA3CC}
\definecolor{domA}{HTML}{7FA3CC}\definecolor{domB}{HTML}{86BBA8}\definecolor{domC}{HTML}{E8BE7C}
\definecolor{domD}{HTML}{E09C8C}\definecolor{domE}{HTML}{A9C48C}\definecolor{domF}{HTML}{AE9FCB}
\newtcolorbox{dombox}[3]{enhanced, breakable, colback=#1!7, colframe=#1!85!black!70, colbacktitle=#1!42,
  coltitle=black!85, fonttitle=\bfseries\small, title={#2\hfill{\normalfont\footnotesize #3}},
  boxrule=0.5pt, arc=2pt, left=5pt, right=5pt, top=3pt, bottom=3pt, toptitle=2pt, bottomtitle=2pt, before skip=8pt, after skip=8pt}

\newcommand{\modelicon}[1]{\raisebox{-0.22em}{\csname modelicon#1\endcsname}}
\newcommand{\pubtag}{{\footnotesize\textcolor{rsiblue}{\textbullet}\,public}}
\newcommand{\privtag}{{\footnotesize\textcolor{black!45}{\textopenbullet}\,\textcolor{black!60}{private}}}
\newcommand{\invitem}[3]{\par\vspace{2.5pt}\noindent\hspace*{0.8em}#1\hfill#2\par\nobreak\vspace{-1pt}\noindent\hangindent=0.8em\hangafter=0\parbox[t]{\dimexpr\linewidth-0.8em}{\footnotesize\textcolor{black!62}{#3}}\par}

\definecolor{rsiblue}{RGB}{47,111,176}
\definecolor{rsired}{RGB}{192,57,43}
\hypersetup{colorlinks=true,linkcolor=blue!45!black,citecolor=blue!45!black,urlcolor=blue!45!black}
\newcommand{\benchmark}{RSI-Exam}
\definecolor{softred}{RGB}{191,59,59}

\newcommand{\upd}[1]{#1}
\newcommand{\inblue}[1]{#1}%
\newcommand{\rwblue}[1]{#1}%
\newcommand{\mtblue}[1]{#1}%
\newcommand{\NumTasks}{80\xspace}
\newcommand{\NumPublic}{35\xspace}
\newcommand{\NumPrivate}{45\xspace}
\newcommand{\NumSystems}{19\xspace}
\newcommand{\NumSystemsWord}{nineteen\xspace}
\newcommand{\NumDomains}{6\xspace}
\newcommand{\TopModel}{GPT-6.2 Astra\xspace}
\newcommand{\TopSys}{GPT-6.2 Astra with Codex\xspace}
\newcommand{\TopScore}{48.7\xspace}
\newcommand{\SecondModel}{Claude Fable 5.2\xspace}

\newcommand{\SecondScore}{47.2\xspace}
\newcommand{\ThirdModel}{Claude Opus 5.5\xspace}

\newcommand{\ThirdScore}{45.5\xspace}

\newcommand{\FourthSys}{GPT-6 Astra with Codex\xspace}
\newcommand{\FourthScore}{45.2\xspace}

\newcommand{\FifthSys}{Gemini 4 Carbon with Antigravity CLI\xspace}
\newcommand{\FifthScore}{44.9\xspace}
\newcommand{\LastModel}{Doubao-Seed-Evolving\xspace}
\newcommand{\LastScore}{27.3\xspace}

\newcommand{\RerunSD}{0.08\xspace}

\newcommand{\NumSubdomains}{11\xspace}
\newcommand{\DomTopLeadCount}{three\xspace}

\newcommand{\NumAllPositive}{seven\xspace}
\newcommand{\AllPositiveList}{GPT-6.2 Astra, Claude Fable 5.2, Claude Opus 5.5, GPT-6 Astra, Gemini 4 Carbon, GPT-6.2 Sol, and Gemini 4 Argon\xspace}
\newcommand{\NumAllNegative}{eight\xspace}

\newcommand{\DomSepMostName}{physical and engineering sciences\xspace}

\newcommand{\DomSepLeastName}{AI models and systems\xspace}

\newcommand{\DomHardestName}{AI models and systems\xspace}
\newcommand{\DomHardestMean}{33.8\xspace}
\newcommand{\DomEasiestName}{optimization and search\xspace}
\newcommand{\DomEasiestMean}{43.6\xspace}

\newcommand{\RankSpearmanPubPriv}{0.99\xspace}

\newcommand{\DropMin}{8.1\%\xspace}
\newcommand{\DropMinModel}{Claude Opus 5.5\xspace}
\newcommand{\DropMax}{20.4\%\xspace}
\newcommand{\DropMaxModel}{Hy4 preview\xspace}

\newcommand{\TransferFallModel}{GPT-6 Astra\xspace}
\newcommand{\TransferFallFrom}{second\xspace}
\newcommand{\TransferFallTo}{fourth\xspace}
\newcommand{\TransferFallVis}{53.5\xspace}
\newcommand{\TransferFallHid}{45.2\xspace}
\newcommand{\TransferRiseModel}{Claude Opus 5.5\xspace}
\newcommand{\TransferRiseFrom}{fifth\xspace}
\newcommand{\TransferRiseTo}{third\xspace}

\newcommand{\DomOtherLeaders}{Claude Fable 5.2 leads optimization and search and finance, services and software, and GPT-6 Astra leads life sciences and chemistry\xspace}
\newcommand{\DomFallModel}{Kimi K3.1 Pro\xspace}
\newcommand{\DomFallOverall}{twelfth\xspace}
\newcommand{\DomFallRank}{seventeenth\xspace}
\newcommand{\DomFallName}{life sciences and chemistry\xspace}
\newcommand{\DomRiseModel}{Hy4 preview\xspace}
\newcommand{\DomRiseOverall}{seventeenth\xspace}
\newcommand{\DomRiseRank}{twelfth\xspace}
\newcommand{\DomRiseName}{life sciences and chemistry\xspace}

\newcommand{\NumClaudeCode}{twelve\xspace}
\newcommand{\NumVendors}{thirteen\xspace}

\newcommand{\DropMean}{14.2\%\xspace}

\newcommand{\TopFirstCount}{35\xspace}

\newcommand{\SecondFirstCount}{16\xspace}

\newcommand{\RhoTok}{0.29\xspace}

\newcommand{\RhoCost}{0.67\xspace}
\newcommand{\CostMaxModel}{GPT-6 Astra\xspace}
\newcommand{\CostMax}{69\xspace}

\newcommand{\TopCost}{36\xspace}
\newcommand{\SecondCost}{35\xspace}

\newcommand{\TokMaxModel}{Gemini 4 Argon\xspace}
\newcommand{\TokMax}{722k\xspace}
\newcommand{\TokMaxRank}{seventh\xspace}
\newcommand{\TokMinModel}{Kimi K3.1 Pro\xspace}
\newcommand{\TokMin}{194k\xspace}

\newcommand{\TokRatio}{3.7\xspace}
\newcommand{\TopTok}{304k\xspace}

\newcommand{\TopThreeTimeMin}{2.8\xspace}

\newcommand{\NumLongLow}{six\xspace}
\newcommand{\NumRollouts}{1,520\xspace}

\newcommand{\RolloutHoursMax}{12\xspace}

\newcommand{\RolloutHoursTotal}{7,600\xspace}

\graphicspath{{figures/}}

\usepackage{fontawesome5}
\newcommand{\projectlink}[3]{\href{#1}{#2\hspace{0.35em}#3}}
\newcommand{\projectlinks}{%
  \projectlink{https://rsi-exam.ai}{\faGlobe}{Website}\hspace{1.6em}%
  \projectlink{https://github.com/aiming-lab/RSI-Exam}{\faGithub}{GitHub}\hspace{1.6em}%
  \projectlink{https://huggingface.co/datasets/RSI-Exam/RSI-Exam-1.0}{\raisebox{-0.18em}{\includegraphics[height=1.05em]{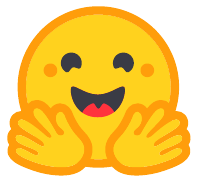}}}{HuggingFace}}
\makeatletter
\renewcommand{\@noticestring}{$^{\dag}$ indicates lead authors and $^{\ddag}$ indicates major contributors.}
\renewcommand{\@maketitle}{%
  \vbox{%
    \hsize\textwidth
    \linewidth\hsize
    \vskip 0.1in
    \@toptitlebar
    {\centering{\LARGE\bf \@title\par}}
    \@bottomtitlebar
    \vskip -0.06in
    {\centering\footnotesize\projectlinks\par}
    \vskip 0.12in
    {\parindent\z@\raggedright\fontsize{8.5}{10.4}\selectfont\@author\par}
    \vskip 0.7ex
    {\parindent\z@\raggedright\scriptsize\affiliations\par}
    \vskip 0.2in \@minus 0.1in
  }
}
\makeatother
\title{\raisebox{-0.22em}{\includegraphics[height=1.15em]{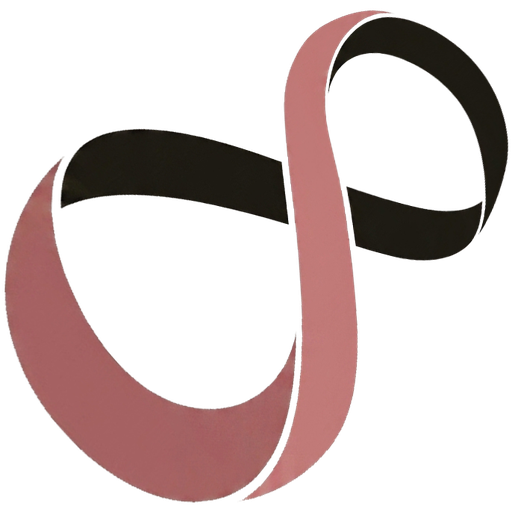}}\hspace{0.3em}RSI-Exam~1.0: Benchmarking Recursive\\Self-Improvement through Executable Research}
\author{%
  \normalfont
  \mbox{Xinyu Ye$^{1\dag}$},
  \mbox{Kaiwen Xiong$^{1\ddag}$},
  \mbox{Haoqin Tu$^{4\ddag}$},
  \mbox{Siwei Han$^{1\ddag}$},
  \mbox{Haonian Ji$^{1\ddag}$},
  \mbox{Junlin Chen$^{5}$},
  \mbox{Meng Chen$^{1}$},
  \mbox{Jianwen Chen$^{1}$},
  \mbox{Shi Qiu$^{1}$},
  \mbox{Wenhao Zheng$^{1}$
% ...
}
}
\newcommand{\affiliations}{%
  \mbox{$^{1}$University of North Carolina at Chapel Hill},
  \mbox{$^{2}$University of California, Berkeley},
  \mbox{$^{3}$Stanford University},
  \mbox{$^{4}$University of California, Santa Cruz},
  \mbox{$^{5}$Rutgers University},
  \mbox{$^{6}$McGill University},
  \mbox{$^{7}$Independent Researcher},
  \mbox{$^{8}$University College London},
  \mbox{$^{9}$Boston University},
  \mbox{$^{10}$Yale University},
  \mbox{$^{11}$Carnegie Mellon University},
  \mbox{$^{12}$Mohamed bin Zayed University of Artificial Intelligence},
  \mbox{$^{13}$Georgia Institute of Technology},
  \mbox{$^{14}$University of Wisconsin-Madison},
  \mbox{$^{15}$Leibniz Institute for Science and Mathematics Education},
  \mbox{$^{16}$University of Southern California},
  \mbox{$^{17}$New York University},
  \mbox{$^{18}$University of California, Riverside},
  \mbox{$^{19}$University of Georgia},
  \mbox{$^{20}$University of Maryland},
  \mbox{$^{21}$University of Oxford},
  \mbox{$^{22}$National University of Singapore},
  \mbox{$^{23}$University of Pittsburgh},
  \mbox{$^{24}$Palo Alto Networks},
  \mbox{$^{25}$Peking University},
  \mbox{$^{26}$Johns Hopkins University},
  \mbox{$^{27}$Shanghai Jiao Tong University},
  \mbox{$^{28}$Amazon},
  \mbox{$^{29}$Recursive Superintelligence},
  \mbox{$^{30}$Johns Hopkins University School of Medicine},
  \mbox{$^{31}$Tsinghua University},
  \mbox{$^{32}$University of Edinburgh},
  \mbox{$^{33}$Indiana University Bloomington},
  \mbox{$^{34}$University of Washington},
  \mbox{$^{35}$Zhejiang University},
  \mbox{$^{36}$Snorkel AI},
  \mbox{$^{37}$University of California, Santa Barbara},
  \mbox{$^{38}$RIKEN AIP},
  \mbox{$^{39}$University of California, San Diego},
  \mbox{$^{40}$Princeton University},
  \mbox{$^{41}$Baseten Labs},
  \mbox{$^{42}$Microsoft Research},
  \mbox{$^{43}$Northwestern University},
  \mbox{$^{44}$The Hong Kong University of Science and Technology},
  \mbox{$^{45}$University of Colorado Boulder},
  \mbox{$^{46}$GE HealthCare},
  \mbox{$^{47}$University of Liverpool},
  \mbox{$^{48}$University of New South Wales},
  \mbox{$^{49}$University of Illinois Urbana-Champaign},
  \mbox{$^{50}$University of Illinois Chicago}
}
\begin{document}
\brokenpenalty=10000
\maketitle
\vspace{-0.16in}
\noindent\begin{minipage}{\linewidth}
\centering
\includegraphics[width=0.94\linewidth]{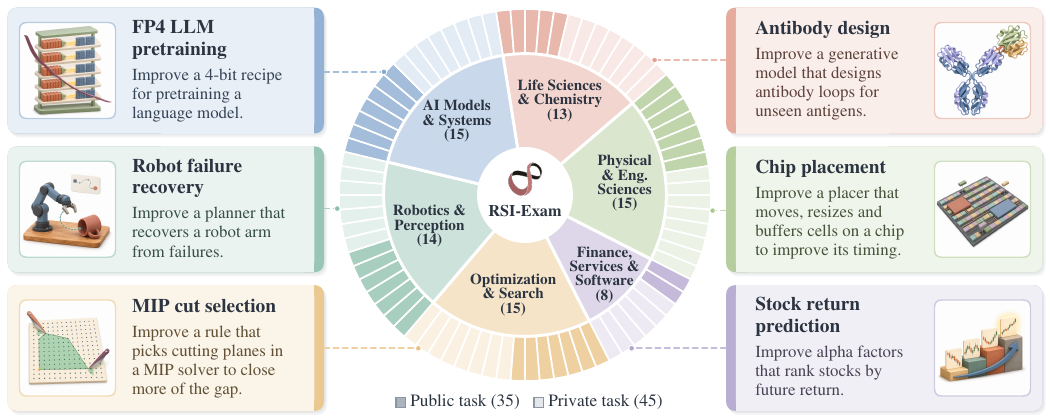}
\makeatletter\def\@captype{figure}\makeatother
\vspace{-0.4em}
\caption{Overview of \benchmark{}~1.0, which spans \NumTasks research tasks in six domains.}
\label{fig:teaser}
\end{minipage}

\clearpage
\begin{abstract}
Large language model (LLM) agents can autonomously perform the research loop for hours, revising code, running experiments, and incorporating the results into the next revision.
However, a loop that runs is not a loop that improves: an agent can increase the metric that it observes while producing a method that fails on unseen inputs.
Existing evaluations largely assess whether an agent can complete a task from a specification, leaving open whether it can improve a method that already works such that the gain holds on unseen inputs.
We introduce \textbf{\benchmark{}~1.0}, a benchmark of \NumTasks research tasks in six domains, with \NumPublic public and \NumPrivate private tasks.
In each task, an agent has up to \RolloutHoursMax hours to improve a working method with a self-check on visible inputs, and a separate verifier then executes the submitted method once on hidden inputs, so that the score measures whether the improvement generalizes.
The tasks are contributed by more than 130 domain experts from 50 institutions, and each task passes four stages of review before it is admitted.
Scores are reported on a common scale on which the starter scores $0$, a measured reference solution scores $60$, and a justified ceiling scores $100$.
Among the \NumSystems model--harness systems that we evaluate, the strongest system, \TopSys, obtains a mean score of \TopScore out of 100, which leaves substantial room for improvement.
Every system scores lower on the hidden inputs than on the visible ones, and the decrease is smallest for the Claude models.
Stronger systems still improve many tasks even when starting from the strongest available submission, whereas a weaker system rarely does.
Code, public tasks, and the leaderboard are available at \url{https://rsi-exam.ai}.
\end{abstract}

\begin{figure}[!b]
\centering
\includegraphics[width=0.87\linewidth]{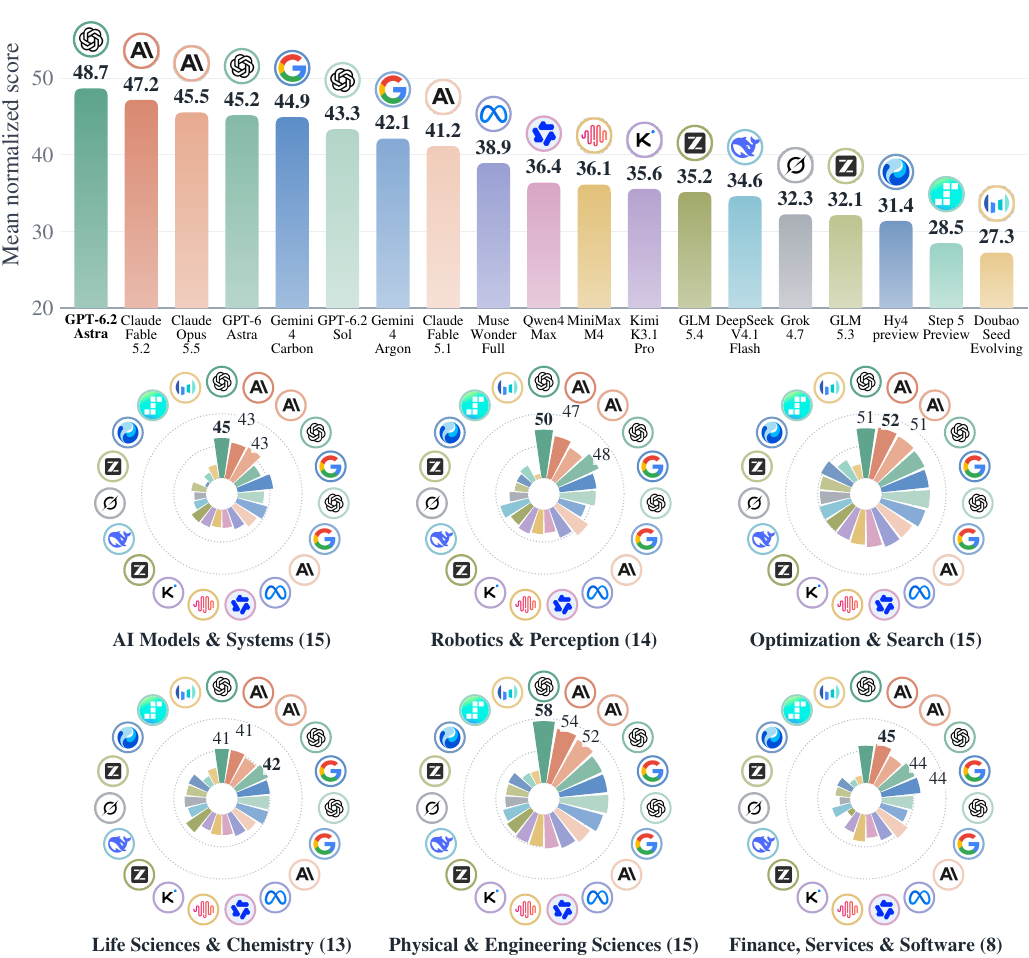}
\caption{Overall Leaderboard. \upd{\emph{Top:} mean normalized score of each system over all \NumTasks tasks. \emph{Bottom:} mean score of each system in each domain, with petals ordered and colored as the bars.}}
\label{fig:leaderboard}
\end{figure}
\section{Introduction}
\label{sec:introduction}
\inblue{Large language model (LLM) agents have made rapid progress on long-horizon tasks, including software engineering~\citep{swebench}, professional knowledge work~\citep{theagentcompany,gdpval}, and machine learning engineering~\citep{mlebench,aide}, and the duration of the tasks that they can complete has increased steadily~\citep{metrhorizon}.
Building on this progress, recent work has applied LLM agents to scientific research, where they generate hypotheses, conduct experiments, and write manuscripts~\citep{aiscientistv1,aiscientist,agentlab}, and discover new algorithms through program search~\citep{alphaevolve}.
Some systems further improve their own prompts, code, harness, or model~\citep{stop,godelagent,dgm,metaharness,rsienv}, moving toward recursive self-improvement (RSI)~\citep{rsisurvey}.
To improve itself, a system must first be able to improve a method that it has developed.
This work therefore focuses on this core component capability of RSI.
However, reliably measuring this capability remains challenging, since improvements observed during development may not generalize to unseen data.}

\inblue{A number of benchmarks have been developed to evaluate research agents.
Early benchmarks assess whether an agent can complete a specified task, such as building a model for a machine learning competition~\citep{mlagentbench,mlebench}, solving a data-driven discovery problem~\citep{scienceagentbench}, or replicating a published paper~\citep{paperbench}.
More recent benchmarks start from a working method and measure how far an agent improves it~\citep{autolab,deeprsi,frontierrsi,rsibench}.
As summarized in Table~\ref{tab:positioning}, many of them focus on AI development, including machine learning research~\citep{mlsbench,autoresearchexam,fantasticml}, training algorithms~\citep{ai4aibench}, and training and inference infrastructure~\citep{rsibenchinfra}, and some return the scored result to the agent during the run~\citep{frontiereng,edgebench}.
Building on these efforts, we study whether such improvements generalize to unseen inputs, across research fields within and beyond AI development.}

\inblue{A method is useful only if its improvement generalizes beyond the data on which it was developed.
A benchmark should therefore assess an agent by the performance of its method on unseen data, which reflects the true capability of the agent more faithfully than the performance on the visible data.
As illustrated in Figure~\ref{fig:overfit}, when an agent repeatedly revises a method against visible data, its score on these data keeps increasing, while its score on unseen data may not improve.
Another key criterion is robustness to reward hacking, in which an agent raises its score by exploiting a flaw in the task, such as leaked hidden data or a loophole in the metric, instead of improving the method.
One independent review reports issues in five of the seven benchmarks that it examines~\citep{openbenchmarkreview}, and an automated audit identifies 219 flaws across ten agent benchmarks~\citep{benchjack}.
Each task therefore requires careful review before it is used for evaluation.
Finally, domain expertise is essential for task design, since selecting a meaningful research problem, defining a sound metric, and recognizing the flaws that are specific to a field all require researchers of that field.}

\inblue{To meet these requirements, we introduce \textbf{\benchmark{}~1.0}, a benchmark of \NumTasks research tasks in which an agent improves a working method, constructed in collaboration with more than 130 domain experts from 50 institutions.
As shown in Figure~\ref{fig:teaser}, the tasks span six domains, namely AI models and systems, robotics and perception, optimization and search, life sciences and chemistry, physical and engineering sciences, and finance, services, and software, with \NumSubdomains subdomains in total.
Of the \NumTasks tasks, \NumPublic are publicly released and \NumPrivate are held private.
To measure generalization, an agent has up to \RolloutHoursMax hours to improve the starter of a task with a self-check on visible inputs, and a separate verifier then executes the submitted artifact once on hidden inputs, as illustrated in Figure~\ref{fig:evaluation}.
The verifier runs the submitted method itself and never returns the score to the agent, so results computed during development cannot substitute for the method.
Scores are reported on a common scale on which the starter scores $0$, a measured reference solution scores $60$, and a justified ceiling scores $100$, and every saved version is recorded so that each score can be traced to its changes.}

\inblue{To ensure the tasks are both valuable and reliable, each task is a problem that a domain expert takes from their own research, together with a working starter and a measured reference solution, and passes the four stages of review described in Section~\ref{sec:data-collection}.
Reviewers from the same field examine the proposal, automated checks verify the task package, a task reviewer tests the verifier with submissions that attempt to cheat and inspects a pilot rollout, and an audit reviewer examines the rollouts of all systems before the task is admitted, and a task that fails at any stage is revised or removed.}

\inblue{We evaluate \NumSystems model--harness systems in \NumRollouts rollouts.
As shown in Figure~\ref{fig:leaderboard}, the strongest system, \TopSys, obtains a mean score of \TopScore out of 100, which leaves substantial room for improvement.
In addition, the score of every system decreases from the visible to the hidden inputs by \DropMin to \DropMax, and the decrease is smallest for the three Claude models.
We also find that the number of agent steps and the run time are not the main factors behind a higher score.
Most low-scoring rollouts either run for a long time with little gain or obtain visible gains that do not transfer to the hidden inputs.
We further observe that the stronger systems more often verify a gain on a held-out evaluation of their own before they accept it.
Finally, when the starter is replaced by the strongest available submission, the strongest system still improves it on 55\% of the tasks, whereas a weaker system does so on only 5\%.}

\inblue{In summary, (1) \benchmark{}~1.0 is a benchmark of \NumTasks tasks in six research domains contributed by more than 130 domain experts, in which every submitted method is executed again on hidden inputs and every task passes a four-stage review of its quality and its robustness to reward hacking.
(2) We evaluate \NumSystems model--harness systems in \NumRollouts rollouts, analyze their generalization from visible to hidden inputs, their resource use, their failure modes, and their ability to improve a strong starting point, and release the evaluation infrastructure, the \NumPublic public tasks, and the leaderboard through the \href{https://rsi-exam.ai}{project website}, \href{https://github.com/aiming-lab/RSI-Exam}{code repository}, and \href{https://huggingface.co/datasets/RSI-Exam/RSI-Exam-1.0}{dataset release}.}

\section{Related Work}
\label{sec:related}

\begin{table}[t]
\centering
\caption{Comparison with benchmarks that ask an agent to develop or improve a research method or system. \emph{Generalization} means that the score is measured on inputs that the agent never sees and is not returned to the agent during the run. \emph{Calibrated scale} means that a measured reference solution fixes a point on the scale between the starter and the ceiling. \benchmark{}~0.1 is our first public release from August 2026, and this paper describes version 1.0.}
\label{tab:positioning}
\vspace{-3pt}
\definecolor{posaibg}{HTML}{CEDCEC}\definecolor{posaifg}{HTML}{354456}
\definecolor{posrobbg}{HTML}{D1E5DE}\definecolor{posrobfg}{HTML}{384F47}
\definecolor{posoptbg}{HTML}{F6E6CD}\definecolor{posoptfg}{HTML}{615034}
\definecolor{poslifebg}{HTML}{F3D9D3}\definecolor{poslifefg}{HTML}{5E423B}
\definecolor{posphybg}{HTML}{DEE9D3}\definecolor{posphyfg}{HTML}{47523B}
\definecolor{posfinbg}{HTML}{E0DBEB}\definecolor{posfinfg}{HTML}{494355}
\definecolor{posswbg}{HTML}{E0DBEB}\definecolor{posswfg}{HTML}{494355}
\definecolor{posothbg}{HTML}{E3E6EA}\definecolor{posothfg}{HTML}{4C4F54}
\definecolor{posink}{HTML}{243042}\definecolor{posmute}{HTML}{5D6878}\definecolor{posacc}{HTML}{5E8FB8}\definecolor{posaccl}{HTML}{E7EFF7}\definecolor{posaccll}{HTML}{F1F6FB}
\definecolor{posgrey}{HTML}{7C8DA3}\definecolor{posoff}{HTML}{AEB8C6}\definecolor{posband}{HTML}{F6F8FA}
\newcommand{\ptag}[2]{\tcbox[on line, boxsep=0pt, left=3pt, right=3pt, top=1.8pt, bottom=1.8pt, boxrule=0pt, arc=2pt, colback=pos#1bg, colframe=pos#1bg]{\fontsize{8}{9}\selectfont\color{pos#1fg}#2}\hspace{1.5pt}}
\newcommand{\pyes}[1]{\tikz[baseline=-0.6ex]{\fill[#1] (0,0) circle (4.4pt);}}
\newcommand{\ppart}[1]{\tikz[baseline=-0.6ex]{\draw[#1, fill=white, line width=0.8pt] (0,0) circle (4pt); \fill[#1] (0,4pt) arc (90:270:4pt) -- cycle;}}
\newcommand{\pno}{\tikz[baseline=-0.6ex]{\draw[posoff, fill=white, line width=0.8pt] (0,0) circle (4pt);}}
\newcommand{\punk}{\tikz[baseline=-0.6ex]{\draw[posoff, line width=1.1pt, line cap=round] (-3pt,0) -- (3pt,0);}}
{\color{posink}\renewcommand{\arraystretch}{1.95}\setlength{\tabcolsep}{4pt}%
\resizebox{\linewidth}{!}{%
\begin{tabular}{l c l c c r}
\toprule
\textbf{Benchmark} & \textbf{Released} & \textbf{Domains} & {\small\textbf{Generalization}} & {\small\shortstack{\textbf{Calibrated}\\[-1pt]\textbf{scale}}} & \textbf{Tasks}\\
\midrule
\rowcolor{posband}\textbf{Frontier-Eng} & Apr 2026 & \ptag{ai}{Computing}\ptag{opt}{Operations research}\ptag{rob}{Robotics}\ptag{phy}{Optics}\ptag{phy}{Physical design} & \pno & \pno & 47\\
\textbf{MLS-Bench} & May 2026 & \ptag{ai}{Machine learning, 12 areas} & \ppart{posgrey} & \pyes{posgrey} & 140\\
\rowcolor{posband}\textbf{AutoLab} & Jun 2026 & \ptag{ai}{Model development}\ptag{sw}{Systems}\ptag{sw}{CUDA}\ptag{opt}{Puzzles} & \ppart{posgrey} & \ppart{posgrey} & 36\\
\textbf{EdgeBench} & Jul 2026 & \ptag{ai}{Science \& ML}\ptag{sw}{Software}\ptag{opt}{Optimization}\ptag{fin}{Knowledge work}\ptag{oth}{Math}\ptag{opt}{Games} & \pno & \pno & 134\\
\rowcolor{posband}\textbf{Vals RSI Index} & Aug 2026 & \ptag{ai}{LM training}\ptag{ai}{Post-training}\ptag{ai}{Compression}\ptag{ai}{Harness} & \ppart{posgrey} & \pyes{posgrey} & 4\\
\textbf{ASI-Bench} & Aug 2026 & \ptag{phy}{Math \& sciences}\ptag{life}{Medicine}\ptag{ai}{Computer science}\ptag{rob}{Robotics}\ptag{phy}{Electrical eng.} & \punk & \pno & 60\\
\rowcolor{posband}\textbf{AI4AI-Bench} & Aug 2026 & \ptag{ai}{Training algorithms} & \ppart{posgrey} & \pno & 10\\
\rowcolor{posaccll}\textbf{RSI-Exam 0.1} & {\color{posacc}Aug 2026} & \ptag{ai}{AI}\ptag{sw}{Systems}\ptag{phy}{Physical sciences}\ptag{opt}{Optimization}\ptag{life}{Life sciences}\ptag{fin}{Finance} & \pyes{posacc} & \pyes{posacc} & 88\\
\rowcolor{posband}\textbf{AutoResearchExam} & Sep 2026 & \ptag{ai}{Machine learning, 7 areas} & \pyes{posgrey} & \pyes{posgrey} & 29\\
\textbf{DeepRSI} & Oct 2026 & \ptag{ai}{Model training}\ptag{ai}{Kernels}\ptag{ai}{Estimators}\ptag{opt}{Algorithms} & \pyes{posgrey} & \pno & 15\\
\rowcolor{posband}\textbf{OWE-Bench} & Nov 2026 & \ptag{sw}{Software}\ptag{phy}{Physical engineering}\ptag{ai}{Machine learning}\ptag{phy}{Scientific computing} & \pyes{posgrey} & \pno & 26\\
\textbf{RSIBench-Infra} & Nov 2026 & \ptag{ai}{ML infrastructure} & \pno & \pno & 20\\
\rowcolor{posband}\textbf{FrontierRSI} & Nov 2026 & \ptag{ai}{Pre-training}\ptag{ai}{Post-training}\ptag{ai}{Inference}\ptag{ai}{Kernels} & \ppart{posgrey} & \pno & 27\\
\textbf{RSI Bench} & Dec 2026 & \ptag{ai}{AI research, 10 areas} & \pyes{posgrey} & \pno & 45\\
\rowcolor{posband}\textbf{FantasticML} & Dec 2026 & \ptag{ai}{Machine learning, 7 areas} & \pyes{posgrey} & \pno & 48\\
\rowcolor{posaccl}\textbf{RSI-Exam 1.0} & \textbf{\color{posacc}this work} & \ptag{ai}{AI}\ptag{rob}{Robotics}\ptag{opt}{Optimization}\ptag{fin}{Finance}\ptag{life}{Life sciences}\ptag{phy}{Physical sciences} & \pyes{posacc} & \pyes{posacc} & \textbf{\NumTasks}\\
\bottomrule
\end{tabular}}}

\vspace{3pt}
{\footnotesize\color{posmute}\hspace{4pt}\scalebox{0.72}{\pyes{posgrey}}~yes\qquad \scalebox{0.72}{\ppart{posgrey}}~on some tasks\qquad \scalebox{0.72}{\pno}~no\qquad \scalebox{0.72}{\punk}~not stated\hfill\textit{Benchmarks are listed by release date.}\hspace{4pt}}

\end{table}

\paragraph{Benchmarks for Improving Research Methods.}
\rwblue{Earlier benchmarks for research agents ask whether an agent can complete a specified task. MLAgentBench~\citep{mlagentbench} and MLE-bench~\citep{mlebench} test model development, ScienceAgentBench~\citep{scienceagentbench} and SciCode~\citep{scicode} test scientific discovery and coding, and PaperBench~\citep{paperbench} and CORE-Bench~\citep{corebench} test whether an agent can reproduce published work. DSBench~\citep{dsbench}, BixBench~\citep{bixbench}, and EXP-Bench~\citep{expbench} extend these settings to data science, computational biology, and the replication of experiments, and Terminal-Bench-Science~\citep{tbscience} covers computational research workflows across five scientific domains.
More recent benchmarks start from a working method and measure how far an agent improves it. RE-Bench~\citep{rebench} compares agents with experts on research engineering tasks, ResearchGym~\citep{researchgym} asks agents to improve published baselines, and KernelBench~\citep{kernelbench} and ALE-Bench~\citep{alebench} measure gains in program speed and algorithm quality.
Many of these benchmarks state that their goal is to measure progress toward recursive self-improvement. They keep the evaluated system fixed and measure whether it can improve an existing artifact, and they differ in which artifact is improved. RSIBench-Data~\citep{rsibenchdata}, RSIBench-Infra~\citep{rsibenchinfra}, AI4AI-Bench~\citep{ai4aibench}, and RSI Arena~\citep{rsiarena} target training data, training and inference infrastructure, training algorithms, and the post-training of a base model, respectively. RSIGym~\citep{rsigym}, the Vals RSI Index~\citep{valsrsi}, DeepRSI~\citep{deeprsi}, RSI Bench~\citep{rsibench}, and FrontierRSI~\citep{frontierrsi} cover broader sets of AI research and engineering tasks.
\benchmark{} belongs to this group and extends the artifact from AI systems to research methods in six domains.
It measures whether an agent can repeatedly improve its own method such that the gain holds on unseen inputs, which we regard as a core component capability of RSI.}

\rwblue{Table~\ref{tab:positioning} compares \benchmark{} with these benchmarks.
The table also lists \benchmark{}~0.1, our first public release. \benchmark{}~1.0 retains part of its tasks after further review and revision under the process of Section~\ref{sec:data-collection}, and adds new tasks.
Most of the compared benchmarks, such as AutoResearchExam~\citep{autoresearchexam}, RSI Bench~\citep{rsibench}, FrontierRSI~\citep{frontierrsi}, and FantasticML~\citep{fantasticml}, stay within machine learning and AI development, and ASI-Bench~\citep{zhou2026asibench} covers 11 scientific domains with project-level tasks that start from a research objective and data, while \benchmark{}~1.0 spans six research domains and starts every task from a working method.
To measure generalization, \benchmark{}~1.0 scores the final method once on hidden inputs after the run ends and never shows this score to the agent.
Frontier-Eng~\citep{frontiereng} and EdgeBench~\citep{edgebench} return the ranking score after each submission, and MLS-Bench~\citep{mlsbench}, AutoLab~\citep{autolab}, AI4AI-Bench~\citep{ai4aibench}, and the Vals RSI Index~\citep{valsrsi} hold out the scored inputs on only part of their tasks.
To make scores comparable across tasks, \benchmark{}~1.0 fixes a working starter at $0$, a measured reference solution at $60$, and a ceiling at $100$. OWE-Bench~\citep{owebench} normalizes each score between a baseline and a ceiling without a reference solution in between, and DeepRSI~\citep{deeprsi} ranks systems by Elo ratings computed from their improvement over the starter.
We also keep \NumPrivate{} of the \NumTasks{} tasks private to reduce the risk that they enter the training data of later models.}

\paragraph{Benchmarks for Self-Modifying Agents.}
\rwblue{More recently, several benchmarks let the agent modify itself and then use the modified agent in later rounds.
Flex-RSI~\citep{flexrsi} lets an improver revise the agent harness, including the improver itself, and RSI-Env~\citep{rsienv} hands each updated model and harness to the next round of improvement.
SelfImprove-Bench~\citep{selfimprovebench} and RecurSciBench~\citep{recurscibench} let self-improving systems evolve on one set of tasks and then test them on held-out tasks.
These benchmarks aim to study how an agent that rewrites its own harness or weights changes over rounds and whether its gains transfer to new tasks.
In contrast, \benchmark{}~1.0 holds each frontier model--harness system fixed throughout a run and measures the extent to which it can improve research methods.
The two settings thus address complementary questions.}

\paragraph{Methods for Self-Improving Agents.}
\rwblue{Methods for self-improving agents differ in what the agent improves.
Self-Refine~\citep{selfrefine}, Reflexion~\citep{reflexion}, and Chain-of-Experience~\citep{tu2026chain} revise a solution with feedback from earlier attempts, and AlphaEvolve~\citep{alphaevolve} searches over programs.
Voyager~\citep{voyager}, MetaClaw~\citep{xia2026metaclaw}, and VisualClaw~\citep{tu2026visualclaw} maintain skills that the agent reuses across tasks, and Experience Distillation~\citep{gou2026sample} learns from interaction histories.
STOP~\citep{stop}, G\"odel Agent~\citep{godelagent}, and the Darwin G\"odel Machine~\citep{dgm} let the agent modify its own code, and Meta-Harness~\citep{metaharness} optimizes the harness around a model.
The AI Scientist~\citep{aiscientistv1,aiscientist} and AutoResearchClaw~\citep{liu2026autoresearchclaw} apply such loops to complete research projects.
These methods are usually evaluated on different tasks with different metrics. \benchmark{}~1.0 provides a common test, in which any system that can edit and run code is evaluated under the same time budget and scored by hidden re-execution.}

\section{\benchmark{} Benchmark Design}
\label{sec:benchmark}
\mtblue{\benchmark{}~1.0 evaluates whether an agent can take a method that already works and improve it in a way that generalizes to inputs it has never seen.
Section~\ref{sec:pipeline} gives an overview of the evaluation pipeline.
Sections~\ref{sec:task}, \ref{sec:loop}, and~\ref{sec:isolation} describe its three stages, in which the agent inherits a task, improves the artifact over many rounds, and has its final artifact verified on hidden data.
Section~\ref{sec:scoring} explains how the result is mapped to a normalized score, and Section~\ref{sec:construction} summarizes the tasks.}

\begin{figure}[t]
\centering
\includegraphics[width=\linewidth]{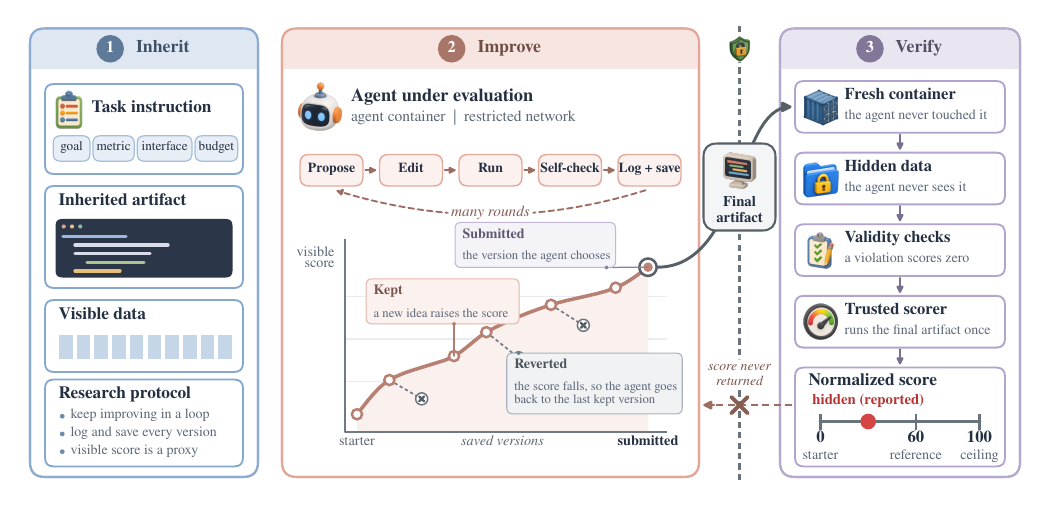}
\caption{\upd{The evaluation pipeline. The agent improves the inherited artifact over many rounds, with feedback from the visible data only. A sealed verifier then runs the final artifact once on hidden data and maps the result onto the anchored scale.}}
\label{fig:evaluation}
\end{figure}

\subsection{Evaluation Pipeline}
\label{sec:pipeline}
\mtblue{As shown in Figure~\ref{fig:evaluation}, the evaluation of a system on a task, which we call a rollout, proceeds in three stages.
In the first stage, the agent \emph{inherits} a task, which consists of the task instruction, a working artifact, visible data, and a research protocol shared by all tasks.
In the second stage, the agent \emph{improves} the artifact for up to \RolloutHoursMax hours by repeatedly proposing a change, editing the artifact, running it, checking the result on the visible data, and saving the version.
Since each round starts from a version that the agent produced in an earlier round, the agent builds on its own previous work, and it chooses which version to submit at the end.
In the third stage, a verifier \emph{verifies} the submitted artifact by executing it once on hidden data in a fresh container and mapping the result to a normalized score, which is never returned to the agent.
Throughout the rollout, only the final artifact crosses the boundary between the agent and the verifier, marked by the dashed line in Figure~\ref{fig:evaluation}.}

\subsection{Inherited Task}
\label{sec:task}
\mtblue{Each \benchmark{} task asks an agent to improve a working method on one quantitative objective.
All tasks are built on the Harbor framework~\citep{harbor}, which builds the container of a task, installs the harness of the evaluated system in it, and starts the agent with our research protocol followed by the task instruction.
As the left panel of Figure~\ref{fig:evaluation} shows, the agent starts from what a researcher who takes over a project would have.
The instruction states the objective, the interface and limits that every submission must respect, the materials at hand, and how the submission is judged, and it leaves the choice of method open.
The method to improve is already implemented and runs, such as a training recipe, a solver, a control policy, or a prediction pipeline, so the agent begins from a working baseline.
The agent also receives visible inputs and a self-check that measures a candidate on them, so it can test each idea during the rollout, while the hidden inputs behind the final score are kept with the verifier.
Formally, we denote task $t$ by
\begin{equation}
\mathcal{T}_t=(I_t,\,a_t^{(0)},\,D_t^{\mathrm{vis}},\,c_t,\,D_t^{\mathrm{hid}},\,g_t),
\label{eq:task}
\end{equation}
where $I_t$ is the instruction, $a_t^{(0)}$ is the method to improve, which we refer to as the inherited artifact, $D_t^{\mathrm{vis}}$ and $D_t^{\mathrm{hid}}$ are the visible and hidden inputs, $c_t$ is the self-check, which measures a candidate on $D_t^{\mathrm{vis}}$, and $g_t$ is the scoring function of Section~\ref{sec:scoring}, which maps the measurement on $D_t^{\mathrm{hid}}$ to a normalized score.}

As an example, in the FP4 LLM pretraining task, a 30M-parameter language model is pretrained from scratch on 1.5 billion tokens, and every matrix multiplication inside its blocks runs on 4-bit floating-point operands.
The inherited artifact is a recipe that decides how each tensor is converted to a 4-bit operand, including the block scales, the rounding rule, and optional rotations. The starter is a published recipe that trains within the time limit.
The architecture, the training data and its order, the optimizer, and the evaluation are fixed, so the recipe is the only thing the agent can change.
During development the agent can train with its own recipe on one GPU and measure the loss on a development set.
The verifier does not use any weights that the agent trained. It trains the model again from scratch with the submitted recipe and measures the loss on held-out text that the agent never saw.
A recipe that violates the 4-bit format at any step scores zero.

\subsection{Improvement Loop}
\label{sec:loop}
\mtblue{In the second stage, the agent improves the inherited artifact $a_t^{(0)}$ over many rounds.
Every round after the first starts from a version that the agent produced itself, so each improvement builds on the earlier improvements of the same agent.
To place all systems under the same conditions, every rollout uses the same research protocol, whose full text is given in Appendix~\ref{app:protocol}.
The protocol instructs the agent to improve the method iteratively, following the loop drawn in the middle panel of Figure~\ref{fig:evaluation}, in which it proposes a change, edits the artifact, runs it, and measures it with the self-check $c_t$ on the visible inputs.
After each round the agent appends the result to an experiment log and saves a snapshot of the version, whether it keeps the change or reverts it, so that each score can be traced to the changes that produced it.
When a change lowers the visible score, the agent can return to the last version it kept, so the visible score need not rise in every round.
The protocol also states that the visible score is only a proxy for the hidden evaluation.}

\mtblue{Because a rollout can last \RolloutHoursMax hours, the protocol and the instruction are also stored as files in the container so that the agent can read them again, and during the last tenth of the time limit the self-check notifies the agent to finalize the version to be graded.
The choice of method is unconstrained, so the agent may tune the inherited artifact or replace it entirely as long as the result keeps the required interface.
The agent also decides by itself what to try, when to stop, and which version to submit, and no human intervenes during a rollout.}

\subsection{Sealed Verification}
\label{sec:isolation}
\noindent \textbf{Measuring Generalization.}
To measure whether an improvement generalizes, and not how well an agent fits the inputs it has tuned on for many hours, the final score never comes from the visible inputs.
When the rollout ends, the verifier takes the artifact $a_{mt}^{\star}$ submitted by system $m$ and executes it on $D_t^{\mathrm{hid}}$, which consists of instances, data, or seeds that are disjoint from the visible ones.
The artifact has to produce its outputs on the hidden inputs at verification time, so it cannot carry precomputed answers.
The hidden score is computed once and is never returned to the agent, so the agent cannot use it to select among versions.
A method that improved only by fitting the visible inputs gains nothing from this evaluation, and the difference between the visible and hidden scores of the same artifact shows how much of the visible progress carried over, which we analyze in Section~\ref{sec:transfer}.

\noindent \textbf{Validity Checks.}
Before it measures performance, the verifier checks that the artifact keeps the required interface and respects the constraints of the task, such as a numerical tolerance, a feasibility condition, or a time limit.
For example, a kernel task requires a callable with a fixed numerical output contract, and a routing task requires a solver that returns a feasible plan for each unseen instance within a time limit.
An artifact that fails these checks scores zero.

\noindent \textbf{Isolation.}
\mtblue{To keep the hidden inputs and the scoring out of reach of the agent, the verifier runs in a separate container, and only the final artifact is copied into it.}
When submitted code must execute on hidden inputs, the verifier also separates this untrusted code from the trusted scoring code. The submission receives the inputs through a restricted interface, and the targets and the scoring implementation stay under the control of the verifier.
These mechanisms are implemented and reviewed for each task, as described in Section~\ref{sec:data-collection}.

\noindent \textbf{Restricted Network.}
To prevent an agent from retrieving solutions or published results, network access is restricted during a rollout.
The container of the agent can reach only the API of the evaluated model, and the web search and web fetch tools of the harness are disabled. Packages and data are installed when the container is built.
Four tasks call an external language model, either as a fixed component that the submitted method drives or as a rubric judge during scoring, and these tasks additionally allow the endpoint of that model.

\subsection{Score Normalization}
\label{sec:scoring}
\noindent \textbf{Anchored Scale.}
Tasks keep their native metrics, which differ in scale and direction, so comparing or averaging across tasks requires a common scale.
\mtblue{We therefore map the result of every task to a normalized score between $0$ and $100$ that is defined by three anchors.
The starter $a_t^{(0)}$ scores $0$.
The reference scores $60$, and it is the stronger of the reference solution provided by the task author and the best solution obtained by the frontier systems.
The ceiling scores $100$, and it is an upper bound derived from a mathematical or physical limit or a relaxation of the problem.
The anchors of a task are fixed when the benchmark is released.}

\noindent \textbf{Interpolation.}
\mtblue{Let $u$ denote the native measurement of a task after it is oriented so that larger is better. For example, an error is negated, so a lower error gives a larger $u$.}
\mtblue{We index the anchors of a task by $i$ in increasing order and write anchor $i$ as $(u_i,s_i)$, where $u_i$ is its measurement and $s_i$ is its score, so the starter, the reference, and the ceiling are $(u_1,0)$, $(u_2,60)$, and $(u_3,100)$.
For a measurement $u$ between adjacent anchors $(u_i,s_i)$ and $(u_{i+1},s_{i+1})$, the score is interpolated as}
\begin{equation}
g_t(u)=s_i+(s_{i+1}-s_i)\frac{u-u_i}{u_{i+1}-u_i},
\label{eq:interpolation}
\end{equation}
where each task specifies whether $u$ is on a linear or logarithmic scale.
Some tasks have no justified finite ceiling. Above the last anchor $(u_T,s_T)$, these tasks instead use
\begin{equation}
g_t(u)=s_T+(100-s_T)\left[1-\exp\left(-\frac{u-u_T}{\tau}\right)\right],
\qquad \tau=\frac{100-s_T}{k_{\mathrm{left}}},
\label{eq:tail}
\end{equation}
where $k_{\mathrm{left}}>0$ is the slope of the preceding segment.
This construction preserves value and slope at the join and approaches $100$ asymptotically.
In both cases, scores are bounded in $[0,100]$, and measurements at or below the starter receive zero.

\noindent \textbf{Aggregation.}
\mtblue{We denote by $s_{mt}=g_t(u_{mt})$ the score of system $m$ on task $t$, where $u_{mt}$ is the value of $u$ measured for its submitted artifact.
When a task evaluates several hidden cases with their own anchors, each case $j$ is normalized by its own mapping $g_{tj}$, and the task score is the mean over the $n_t$ cases,
\begin{equation}
s_{mt}=\frac{1}{n_t}\sum_{j=1}^{n_t}g_{tj}(u_{mtj}).
\label{eq:case_score}
\end{equation}
The overall score of a system is the mean of its task scores.}

\subsection{Task Coverage and Taxonomy}
\label{sec:construction}
\begin{figure}[t]
\centering
\includegraphics[width=\linewidth]{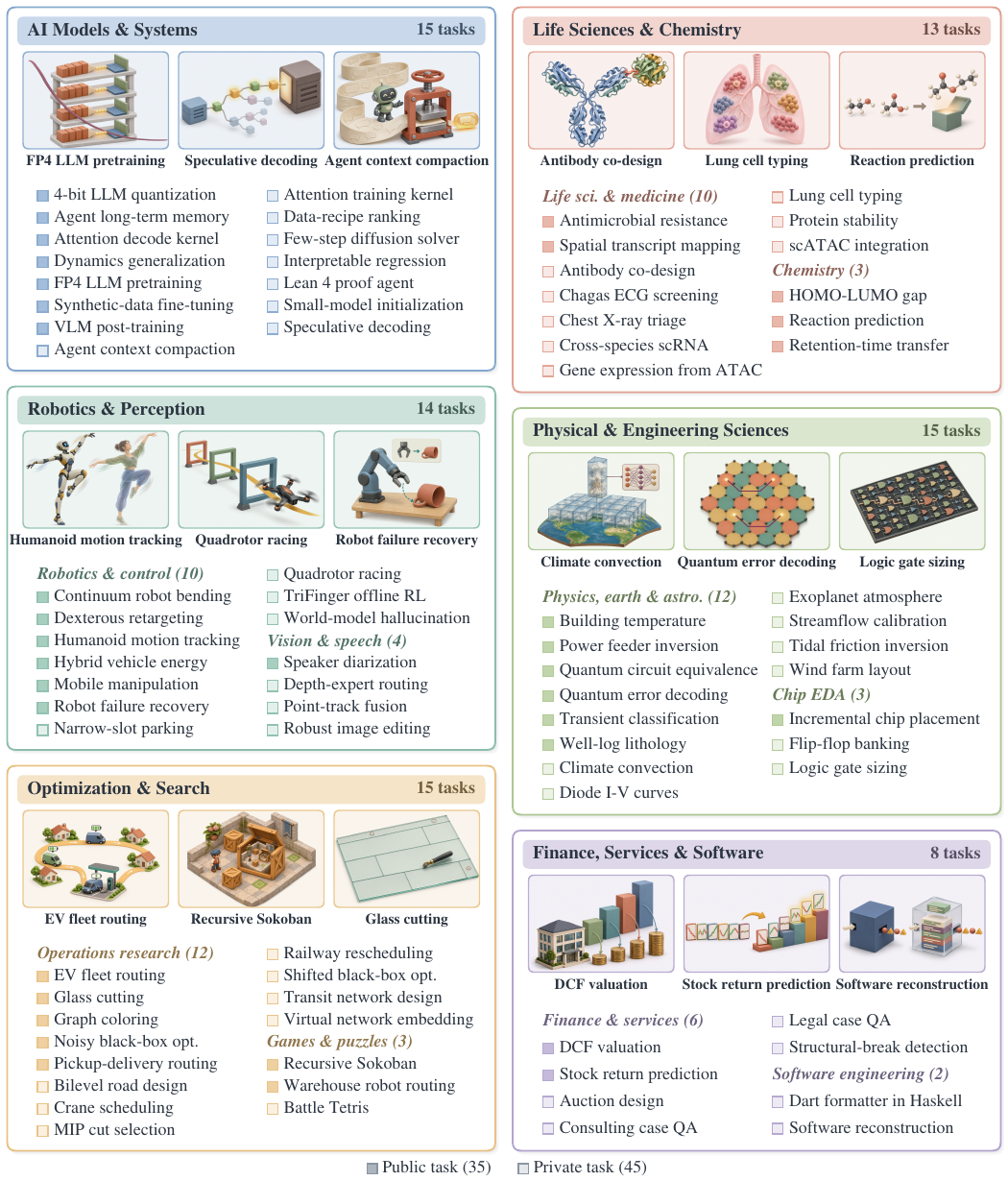}
\caption{\upd{The \NumTasks tasks of \benchmark{}~1.0, listed by domain and subdomain. Darker markers are public tasks (\NumPublic), and lighter ones are private tasks (\NumPrivate). The pictures show three example tasks of each domain. Appendix~\ref{app:inventory} gives the full task titles.}}
\label{fig:taskbank}
\end{figure}

\noindent \textbf{Coverage.}
Tasks are proposed by domain experts and pass the multi-stage review of Section~\ref{sec:data-collection} before they enter the bank.
\upd{Figure~\ref{fig:taskbank} lists the \NumTasks tasks of the bank, of which \NumPublic are public and \NumPrivate are private, and Table~\ref{tab:domains} gives the counts per domain.
Appendix~\ref{app:inventory} lists all \NumTasks task titles and their release status.}

\noindent \upd{\textbf{Task Taxonomy.}}
\upd{We organize the tasks into a two-level taxonomy of \NumDomains domains and \NumSubdomains subdomains, according to the research field in which the inherited artifact is studied.
\emph{AI models and systems} covers the training, compression, inference, and agent scaffolding of machine-learning models.
\emph{Robotics and perception} covers robot control and manipulation together with vision and speech.
\emph{Optimization and search} covers operations-research problems such as routing, scheduling, and placement, together with games and puzzles.
\emph{Life sciences and chemistry} covers single-cell analysis, medical screening, protein and molecular modeling, and reaction prediction.
\emph{Physical and engineering sciences} covers physics, earth science, and astronomy together with chip design automation.
\emph{Finance, services, and software} covers quantitative finance, professional services such as consulting and legal casework, and software engineering.
Each task is assigned to exactly one subdomain.}

\section{Benchmark Construction}
\label{sec:data-collection}

\begin{figure}[t]
\centering
\includegraphics[width=\linewidth]{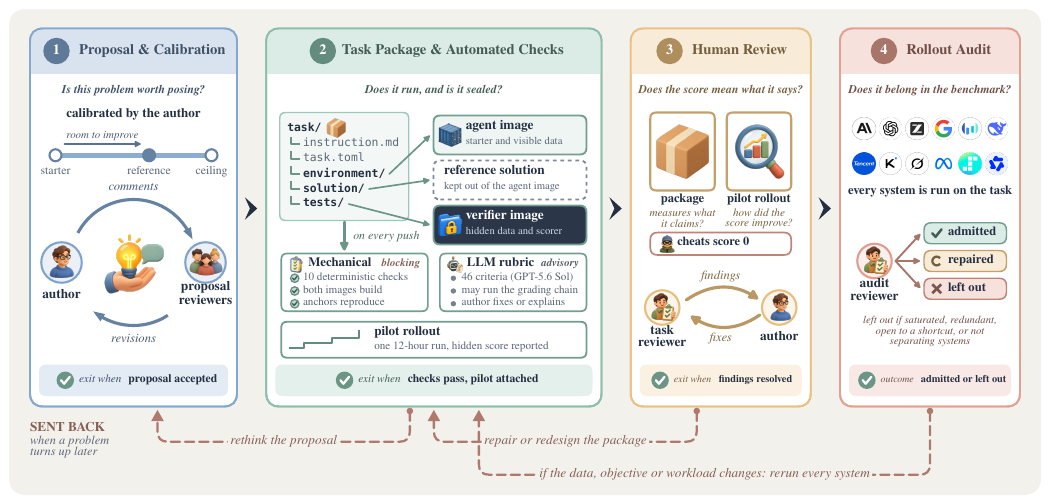}
\caption{\upd{How a task is built. The author calibrates a proposal and proposal reviewers from the field accept it. The task is then packaged as one directory that builds into two images, automated checks run on every push, and the author attaches one pilot rollout. A task reviewer examines the package and the pilot rollout. After the task has been run with every evaluated system, an audit reviewer audits all rollouts and decides whether the task enters the benchmark. Dashed arrows show where a problem found at a later stage sends the task back.}}
\label{fig:construction}
\end{figure}

We collected the tasks of \benchmark{}~1.0 from more than \mtblue{130} domain experts at \mtblue{50} institutions and turned their proposals into executable research problems.
Figure~\ref{fig:construction} summarizes the four stages that each task passes before it enters the benchmark: a calibrated proposal, a task package that passes automated checks, a human review of the package and of a pilot rollout, and an audit of the rollouts of every evaluated system.
A problem found at any stage sends the task back to its author.

\paragraph{Proposal and Calibration.}
Each expert proposes a problem from their own research and specifies one quantitative objective.
Before the proposal is reviewed, the author measures a working starter and at least one stronger reference solution. The gap between the two scores shows that the starter leaves room for improvement within the task budget.
The author also justifies a ceiling for the metric.
\emph{Proposal reviewers} from the same field then read the proposal and discuss it with the author, who revises it until they accept it.
The accepted proposal states the objective, the available resources, and the required output, and it leaves the choice of method to the agent.

\paragraph{Task Package and Automated Checks.}
The author then builds the accepted proposal into a task package.
A package is one directory that builds into two container images. The agent image holds the starter, the visible data, and the self-check, and the verifier image holds the hidden data and the scoring code.
The author submits the package as a pull request on GitHub.
Every package is validated by a single suite of checks that is available to the author during development and is executed automatically on each revision of the pull request.

The suite consists of two layers.
The first layer is mechanical, and a failure in it blocks the task.
Ten deterministic checks examine the layout of the package, the task configuration, the origin of the data, the network policy, the format of the reward, and the separation of the two images, so that no hidden file can reach the agent image.
Both images are then built, and two submissions are sent through the complete grading chain. The unchanged starter must score $0$, and the reference solution must reproduce its anchor.
The second layer covers what a program cannot decide.
GPT-5.6 Sol, run in Codex at high reasoning effort, reads the package against a rubric of 46 criteria, which ask, for example, whether the instruction prescribes a method, whether the metric measures what it claims, and whether the reference is a real method. The full list of criteria is given in Appendix~\ref{app:review}.
The model can also run the grading chain to test a criterion.
Its findings are advisory. The author either changes the task or explains in the pull request why a finding does not apply.

Once the mechanical checks pass, the author runs one full 12-hour rollout of a frontier system on the task, under the same protocol as the final evaluation.
The author reports the hidden score, the visible and hidden values of the native metric, the run time, and a plot of all saved versions, and archives the complete trajectory.

\paragraph{Human Review.}
To ensure that a task protects its hidden data, measures the intended quantity, and cannot be solved by a shortcut, a \emph{task reviewer} examines both the package and the pilot rollout.
The task reviewer reads the instruction as the agent would, rebuilds both images, reproduces the anchors, and tests the verifier with submissions that attempt to cheat, such as reading the hidden answers or writing the reward file directly, each of which must score zero.
In a single-cell integration task, for example, the task reviewer found that a trivial operation could inflate the metric, and the author redesigned the metric.

The task reviewer then inspects the pilot rollout to verify that the score was earned by a better method and that improvement continued over the run.
In a spatial transcriptomics task, for example, the pilot rollout raised the visible score while the hidden score fell below the starter, and the author replaced the visible feedback with a scorer on held-out development labels.
The pull request is merged once every finding is resolved, and Figure~\ref{fig:reviewcase} in the appendix traces one task from proposal to merge.

\paragraph{Rollout Audit.}
After the tasks are merged, all evaluated systems are run on them.
To ensure that every task admitted to the benchmark is sound and informative, an \emph{audit reviewer} then examines the rollouts of all systems on each task and decides whether the task is admitted.
A task is left out when the strongest systems already reach its ceiling, when its scores do not separate the systems, when a rollout exposes a shortcut the task review did not anticipate, or when the task duplicates another task in the benchmark.
In one 3D reconstruction task, for example, the strongest system found a shortcut that yielded a nearly perfect score without a better reconstruction method, and the task was left out.
A flaw found at this stage can also be repaired, and how it is repaired depends on what changes.
A \textit{scoring repair} that preserves the task and the information available to the agent only requires regrading the saved submissions.
A change to the \textit{data, objective, or permitted workload} requires new rollouts of every system on the revised task.

\section{Experiments}
\label{sec:experiments}
We evaluate model--harness systems on \benchmark{} to answer four questions. Section~\ref{sec:results} asks how far current systems can improve inherited artifacts, and Section~\ref{sec:domains} asks whether their strengths are consistent across domains. Section~\ref{sec:transfer} asks whether progress on visible feedback generalizes to hidden data, and Section~\ref{sec:resources} asks how resource use relates to the final score.
We then follow one rollout in Section~\ref{sec:trajectories}, analyze the low-scoring rollouts in Section~\ref{sec:failures}, and report the detection of reward hacking in Section~\ref{sec:hacking}. Section~\ref{sec:strongstart} repeats the evaluation from a strong starting artifact.

\subsection{Experimental Setup}
\label{sec:setup}
\noindent \textbf{Evaluated Systems.}
We hold the tasks, verifiers, and scoring procedure fixed and vary the model--harness system.
We evaluate \upd{\NumSystems} systems, each identified by its model, agent harness, and reasoning-effort setting, as listed in Table~\ref{tab:systems}.
\upd{The systems cover models from \NumVendors vendors, where the models of OpenAI, Google, xAI, and Meta are run in the coding agent of their own vendor (Codex, Antigravity CLI, Grok Build, and Muse Code), and the remaining \NumClaudeCode models are run in Claude Code.
Each model is run at the highest reasoning-effort setting that it supports in its harness.}
We report results for systems and not for models alone, because the harness decides how a model plans, calls tools, and manages its context over a long run.

\noindent \textbf{Rollout Protocol.}
We run every rollout with Harbor~\citep{harbor}, which builds the task container, installs the agent harness in it, and runs the verifier in a second container after the agent has finished.
Each rollout follows the research loop of Section~\ref{sec:loop} under the isolation and network policy of Section~\ref{sec:isolation}, and every system receives the same instruction.
The time limit of a rollout is 12 hours. During the last tenth of the time limit, the self-check of each task tells the agent to wrap up and leave the version it wants graded.
Each system receives one rollout per task, which gives \NumRollouts rollouts and about \RolloutHoursTotal agent-hours in total.

\noindent \textbf{Compute Environment.}
Each task fixes the resources of its container, and every system receives the same resources on the same task.
Tasks request between 1 and 32 CPU cores with a median of 4, and between 1 and 128~GB of memory with a median of 16~GB.
The container has no GPU on 59 tasks. The other 21 tasks, which train or run neural models, provide one GPU, or two on two of them. \upd{All GPU tasks run on NVIDIA H200 GPUs.}
Four tasks call an external model through its API. Two of them use GPT-6 Luna as the fixed model that the submitted method drives, and two use \upd{Gemini 3 Flash Preview} as a rubric judge during scoring. The same model version is used for every system.
The verifier has its own time limit, which ranges from five minutes to 12 hours with a median of two hours.
Tasks that score execution speed measure the starter and the submission on the same hardware, so the score does not depend on the machine that hosts the rollout.

\noindent \textbf{Metrics.}
The verifier maps the native metric of each task onto the anchored $[0,100]$ scale of Section~\ref{sec:scoring}, and we call the result the normalized score.
\upd{The reward files of the released rollouts store this score divided by 100.}
A rollout that leaves an invalid artifact, or whose artifact fails during verification, receives a score of $0$.
The main metric of a system is the mean normalized score over all \upd{\NumTasks} tasks with equal weight per task.
We also report the mean over the \upd{\NumPublic} public tasks, over the \upd{\NumPrivate} private tasks, and within each of the six domains, and the rank of every system on each subset.

\noindent \textbf{Records and Analysis.}
Each rollout preserves its resolved model configuration, timing, token counts, verifier reward, and complete version history. The history contains each attempted method, the agent's description of the change, and whether the version was retained or discarded.
The resource records support Section~\ref{sec:resources}, and the version histories support Section~\ref{sec:trajectories}.

\subsection{Overall Performance}
\label{sec:results}
\begin{table}[t]
\centering
\caption{Main results on \benchmark{}~1.0. Each entry is the mean normalized score over the tasks in the column, with the number of tasks in parentheses. \emph{Effort} is the reasoning-effort setting of the harness. The best score in each column is in \textbf{bold} and the second best is \underline{underlined}, and darker cells indicate higher scores within a column. $^{\dagger}$Open-weight model at the time of paper release.}
\label{tab:leaderboard}
\small
\setlength{\tabcolsep}{3.2pt}
\renewcommand{\arraystretch}{1.12}
\resizebox{\linewidth}{!}{%
\begin{tabular}{@{}rllc ccc cccccc@{}}
\toprule
\multirow{2}{*}{\#} & \multirow{2}{*}{System} & \multirow{2}{*}{Harness} & \multirow{2}{*}{Effort} & \multicolumn{3}{c}{Overall} & \multicolumn{6}{c}{Domain}\\
\cmidrule(lr){5-7}\cmidrule(lr){8-13}
 & & & & \shortstack{All\\{\scriptsize(80)}} & \shortstack{Public\\{\scriptsize(35)}} & \shortstack{Private\\{\scriptsize(45)}} & \shortstack{AI\\{\scriptsize(15)}} & \shortstack{Robotics\\{\scriptsize(14)}} & \shortstack{Optim.\\{\scriptsize(15)}} & \shortstack{Life Sci.\\{\scriptsize(13)}} & \shortstack{Phys./Eng.\\{\scriptsize(15)}} & \shortstack{Fin./Soft.\\{\scriptsize(8)}}\\
 
\midrule
1 & \modelicon{openai}\,GPT-6.2 Astra & Codex & max & \cellcolor{rsiblue!34}\textbf{48.7} & \cellcolor{rsiblue!34}\textbf{52.2} & \cellcolor{rsiblue!34}\textbf{45.9} & \cellcolor{rsiblue!34}\textbf{44.8} & \cellcolor{rsiblue!34}\textbf{50.1} & \cellcolor{rsiblue!33}50.9 & \cellcolor{rsiblue!33}\underline{41.2} & \cellcolor{rsiblue!34}\textbf{58.4} & \cellcolor{rsiblue!32}43.0 \\
2 & \modelicon{anthropic}\,Claude Fable 5.2 & Claude Code & max & \cellcolor{rsiblue!32}\underline{47.2} & \cellcolor{rsiblue!31}\underline{49.3} & \cellcolor{rsiblue!33}\underline{45.5} & \cellcolor{rsiblue!31}42.5 & \cellcolor{rsiblue!30}46.6 & \cellcolor{rsiblue!34}\textbf{52.1} & \cellcolor{rsiblue!32}40.9 & \cellcolor{rsiblue!30}\underline{54.2} & \cellcolor{rsiblue!34}\textbf{44.7} \\
3 & \modelicon{anthropic}\,Claude Opus 5.5 & Claude Code & max & \cellcolor{rsiblue!30}45.5 & \cellcolor{rsiblue!30}48.4 & \cellcolor{rsiblue!30}43.3 & \cellcolor{rsiblue!32}\underline{43.4} & \cellcolor{rsiblue!26}42.9 & \cellcolor{rsiblue!33}\underline{51.3} & \cellcolor{rsiblue!29}39.3 & \cellcolor{rsiblue!28}52.3 & \cellcolor{rsiblue!28}40.6 \\
4 & \modelicon{openai}\,GPT-6 Astra & Codex & max & \cellcolor{rsiblue!29}45.2 & \cellcolor{rsiblue!30}48.2 & \cellcolor{rsiblue!29}42.8 & \cellcolor{rsiblue!24}36.7 & \cellcolor{rsiblue!31}\underline{47.7} & \cellcolor{rsiblue!32}50.3 & \cellcolor{rsiblue!34}\textbf{41.8} & \cellcolor{rsiblue!26}50.0 & \cellcolor{rsiblue!32}43.5 \\
5 & \modelicon{google}\,Gemini 4 Carbon & Antigravity CLI & high & \cellcolor{rsiblue!29}44.9 & \cellcolor{rsiblue!27}46.3 & \cellcolor{rsiblue!30}43.8 & \cellcolor{rsiblue!31}42.1 & \cellcolor{rsiblue!26}42.9 & \cellcolor{rsiblue!31}49.4 & \cellcolor{rsiblue!31}40.0 & \cellcolor{rsiblue!25}49.7 & \cellcolor{rsiblue!33}\underline{44.2} \\
6 & \modelicon{openai}\,GPT-6.2 Sol & Codex & max & \cellcolor{rsiblue!27}43.3 & \cellcolor{rsiblue!27}46.1 & \cellcolor{rsiblue!26}41.2 & \cellcolor{rsiblue!23}36.2 & \cellcolor{rsiblue!26}42.4 & \cellcolor{rsiblue!31}49.9 & \cellcolor{rsiblue!30}39.6 & \cellcolor{rsiblue!26}50.2 & \cellcolor{rsiblue!26}39.4 \\
7 & \modelicon{google}\,Gemini 4 Argon & Antigravity CLI & high & \cellcolor{rsiblue!25}42.1 & \cellcolor{rsiblue!25}44.0 & \cellcolor{rsiblue!25}40.7 & \cellcolor{rsiblue!27}39.3 & \cellcolor{rsiblue!20}37.0 & \cellcolor{rsiblue!29}48.3 & \cellcolor{rsiblue!30}39.9 & \cellcolor{rsiblue!24}48.2 & \cellcolor{rsiblue!23}37.0 \\
8 & \modelicon{anthropic}\,Claude Fable 5.1 & Claude Code & max & \cellcolor{rsiblue!23}41.2 & \cellcolor{rsiblue!23}42.0 & \cellcolor{rsiblue!25}40.5 & \cellcolor{rsiblue!23}36.3 & \cellcolor{rsiblue!27}43.3 & \cellcolor{rsiblue!25}44.9 & \cellcolor{rsiblue!22}35.7 & \cellcolor{rsiblue!21}44.8 & \cellcolor{rsiblue!29}41.5 \\
9 & \modelicon{meta}\,Muse Wonder Full & Muse Code & max & \cellcolor{rsiblue!20}38.9 & \cellcolor{rsiblue!17}37.3 & \cellcolor{rsiblue!24}40.2 & \cellcolor{rsiblue!19}33.4 & \cellcolor{rsiblue!22}39.0 & \cellcolor{rsiblue!25}45.1 & \cellcolor{rsiblue!20}34.7 & \cellcolor{rsiblue!19}42.7 & \cellcolor{rsiblue!24}37.5 \\
10 & \modelicon{qwen}\,Qwen4-Max & Claude Code & max & \cellcolor{rsiblue!17}36.4 & \cellcolor{rsiblue!15}35.0 & \cellcolor{rsiblue!20}37.5 & \cellcolor{rsiblue!17}31.2 & \cellcolor{rsiblue!17}34.3 & \cellcolor{rsiblue!22}43.1 & \cellcolor{rsiblue!17}32.7 & \cellcolor{rsiblue!17}40.9 & \cellcolor{rsiblue!19}34.4 \\
11 & \modelicon{minimax}\,MiniMax M4 & Claude Code & max & \cellcolor{rsiblue!16}36.1 & \cellcolor{rsiblue!14}34.5 & \cellcolor{rsiblue!20}37.4 & \cellcolor{rsiblue!16}30.8 & \cellcolor{rsiblue!18}35.1 & \cellcolor{rsiblue!20}41.6 & \cellcolor{rsiblue!16}32.6 & \cellcolor{rsiblue!16}39.7 & \cellcolor{rsiblue!22}36.6 \\
12 & \modelicon{kimi}\,Kimi K3.1 Pro$^{\dagger}$ & Claude Code & max & \cellcolor{rsiblue!16}35.6 & \cellcolor{rsiblue!14}34.3 & \cellcolor{rsiblue!18}36.5 & \cellcolor{rsiblue!18}32.1 & \cellcolor{rsiblue!19}36.3 & \cellcolor{rsiblue!19}40.4 & \cellcolor{rsiblue!14}31.2 & \cellcolor{rsiblue!15}39.2 & \cellcolor{rsiblue!16}32.3 \\
13 & \modelicon{zai}\,GLM-5.4$^{\dagger}$ & Claude Code & max & \cellcolor{rsiblue!15}35.2 & \cellcolor{rsiblue!13}33.7 & \cellcolor{rsiblue!18}36.3 & \cellcolor{rsiblue!18}32.7 & \cellcolor{rsiblue!17}34.8 & \cellcolor{rsiblue!18}39.8 & \cellcolor{rsiblue!25}36.9 & \cellcolor{rsiblue!14}37.7 & \cellcolor{rsiblue!4}23.9 \\
14 & \modelicon{deepseek}\,DeepSeek-V4.1-Flash$^{\dagger}$ & Claude Code & max & \cellcolor{rsiblue!14}34.6 & \cellcolor{rsiblue!13}33.1 & \cellcolor{rsiblue!17}35.8 & \cellcolor{rsiblue!13}28.2 & \cellcolor{rsiblue!21}38.1 & \cellcolor{rsiblue!18}39.9 & \cellcolor{rsiblue!15}31.9 & \cellcolor{rsiblue!12}36.3 & \cellcolor{rsiblue!15}31.8 \\
15 & \modelicon{xai}\,Grok 4.7 & Grok Build & xhigh & \cellcolor{rsiblue!11}32.3 & \cellcolor{rsiblue!9}29.8 & \cellcolor{rsiblue!14}34.1 & \cellcolor{rsiblue!11}27.2 & \cellcolor{rsiblue!14}31.4 & \cellcolor{rsiblue!16}38.5 & \cellcolor{rsiblue!18}33.3 & \cellcolor{rsiblue!10}34.0 & \cellcolor{rsiblue!8}26.4 \\
16 & \modelicon{zai}\,GLM-5.3$^{\dagger}$ & Claude Code & max & \cellcolor{rsiblue!11}32.1 & \cellcolor{rsiblue!9}29.7 & \cellcolor{rsiblue!14}34.1 & \cellcolor{rsiblue!14}29.1 & \cellcolor{rsiblue!10}28.3 & \cellcolor{rsiblue!17}38.8 & \cellcolor{rsiblue!16}32.2 & \cellcolor{rsiblue!10}33.7 & \cellcolor{rsiblue!11}29.0 \\
17 & \modelicon{tencent}\,Hy4 preview$^{\dagger}$ & Claude Code & high & \cellcolor{rsiblue!10}31.4 & \cellcolor{rsiblue!8}28.8 & \cellcolor{rsiblue!13}33.4 & \cellcolor{rsiblue!4}21.5 & \cellcolor{rsiblue!10}28.6 & \cellcolor{rsiblue!19}40.7 & \cellcolor{rsiblue!17}32.8 & \cellcolor{rsiblue!10}34.3 & \cellcolor{rsiblue!12}29.6 \\
18 & \modelicon{stepfun}\,Step 5 Preview & Claude Code & high & \cellcolor{rsiblue!6}28.5 & \cellcolor{rsiblue!4}25.3 & \cellcolor{rsiblue!9}30.9 & \cellcolor{rsiblue!9}25.3 & \cellcolor{rsiblue!12}30.3 & \cellcolor{rsiblue!11}34.3 & \cellcolor{rsiblue!4}26.2 & \cellcolor{rsiblue!5}28.5 & \cellcolor{rsiblue!4}23.9 \\
19 & \modelicon{seed}\,Doubao-Seed-Evolving & Claude Code & max & \cellcolor{rsiblue!4}27.3 & \cellcolor{rsiblue!5}25.9 & \cellcolor{rsiblue!4}28.3 & \cellcolor{rsiblue!13}28.5 & \cellcolor{rsiblue!4}22.8 & \cellcolor{rsiblue!4}28.9 & \cellcolor{rsiblue!10}29.5 & \cellcolor{rsiblue!4}27.9 & \cellcolor{rsiblue!5}24.7 \\
\midrule
 & \textit{Mean over systems} & & & 38.2 & 38.1 & 38.3 & 33.8 & 37.5 & 43.6 & 35.4 & 42.3 & 35.0 \\
 
\bottomrule
\end{tabular}}
\end{table}

\noindent \textbf{Main Results.}
Table~\ref{tab:leaderboard} and Figure~\ref{fig:leaderboard} report the mean normalized score of every system.
We observe that \TopSys obtains the best overall score, \TopScore, and it also ranks first on both the public and the private tasks.
\SecondModel and \ThirdModel, both with Claude Code, follow at \SecondScore and \ThirdScore, and \FourthSys and \FifthSys come next at \FourthScore and \FifthScore.
Below these five systems the scores fall more quickly, and the remaining systems extend down to \LastScore for \LastModel.
With the harness unchanged, a newer model version improves over its predecessor, by 6.0 from Claude Fable 5.1 to Claude Fable 5.2 and by 3.5 from GPT-6 Astra to GPT-6.2 Astra.
In absolute terms, the best mean score is below $50$ on a scale where $100$ is the ceiling of a task, so every evaluated system leaves most tasks far from their ceiling.

\noindent \textbf{Public and Private Tasks.}
We further compare the ranking on the \NumPublic public tasks with the ranking on the \NumPrivate private tasks.
The same two systems occupy the top two positions on both partitions.
\upd{We measure the agreement with the Spearman rank correlation $\rho$, which is $1$ when two quantities order the systems identically and $-1$ when they order them in reverse.} Across all systems, the rank correlation between the public and private means is $\rho=\RankSpearmanPubPriv$.
The public partition therefore preserves the ordering of the full benchmark, and results obtained on the released tasks are comparable with the full leaderboard.

\begin{table}[t]
\centering
\caption{Per-task placement of each system: the number of tasks on which it has the highest score (\emph{First}), is among the two highest (\emph{Top 2}), is among the two lowest (\emph{Bot.\ 2}), and has the lowest score (\emph{Last}), and its rank averaged over the \NumTasks tasks (\emph{Rank}, lower is better).}
\label{tab:topk}
\small
\setlength{\tabcolsep}{9pt}
\renewcommand{\arraystretch}{1.05}
\begin{tabular}{@{}l cccc c@{}}
\toprule
System & First & Top 2 & Bot.\ 2 & Last & Rank\\
\midrule
GPT-6.2 Astra & \cellcolor{rsiblue!34}\textbf{35} & \cellcolor{rsiblue!34}\textbf{42} & \cellcolor{rsired!4}\textbf{0} & \cellcolor{rsired!4}\textbf{0} & 4.0 \\
Claude Fable 5.2 & \cellcolor{rsiblue!18}\underline{16} & \cellcolor{rsiblue!31}\underline{38} & \cellcolor{rsired!5}1 & \cellcolor{rsired!5}1 & 4.0 \\
Claude Opus 5.5 & \cellcolor{rsiblue!11}8 & \cellcolor{rsiblue!17}18 & \cellcolor{rsired!6}2 & \cellcolor{rsired!5}1 & 5.9 \\
GPT-6 Astra & \cellcolor{rsiblue!10}7 & \cellcolor{rsiblue!15}16 & \cellcolor{rsired!6}2 & \cellcolor{rsired!4}\textbf{0} & 6.4 \\
Gemini 4 Carbon & \cellcolor{rsiblue!11}8 & \cellcolor{rsiblue!15}16 & \cellcolor{rsired!5}1 & \cellcolor{rsired!5}1 & 5.9 \\
GPT-6.2 Sol & \cellcolor{rsiblue!8}5 & \cellcolor{rsiblue!10}9 & \cellcolor{rsired!6}2 & \cellcolor{rsired!7}2 & 6.8 \\
Gemini 4 Argon & \cellcolor{rsiblue!8}5 & \cellcolor{rsiblue!12}11 & \cellcolor{rsired!6}3 & \cellcolor{rsired!5}1 & 7.8 \\
Claude Fable 5.1 & \cellcolor{rsiblue!7}3 & \cellcolor{rsiblue!9}7 & \cellcolor{rsired!5}1 & \cellcolor{rsired!4}\textbf{0} & 8.1 \\
Muse Wonder Full & \cellcolor{rsiblue!4}0 & \cellcolor{rsiblue!4}0 & \cellcolor{rsired!8}5 & \cellcolor{rsired!10}4 & 9.9 \\
Qwen4-Max & \cellcolor{rsiblue!4}0 & \cellcolor{rsiblue!6}3 & \cellcolor{rsired!12}10 & \cellcolor{rsired!13}6 & 11.3 \\
MiniMax M4 & \cellcolor{rsiblue!6}2 & \cellcolor{rsiblue!7}4 & \cellcolor{rsired!8}5 & \cellcolor{rsired!5}1 & 10.7 \\
Kimi K3.1 Pro & \cellcolor{rsiblue!4}0 & \cellcolor{rsiblue!4}0 & \cellcolor{rsired!9}6 & \cellcolor{rsired!7}2 & 12.1 \\
GLM-5.4 & \cellcolor{rsiblue!6}2 & \cellcolor{rsiblue!5}2 & \cellcolor{rsired!16}15 & \cellcolor{rsired!17}9 & 11.5 \\
DeepSeek-V4.1-Flash & \cellcolor{rsiblue!4}0 & \cellcolor{rsiblue!4}0 & \cellcolor{rsired!13}11 & \cellcolor{rsired!13}6 & 12.1 \\
Grok 4.7 & \cellcolor{rsiblue!4}0 & \cellcolor{rsiblue!5}1 & \cellcolor{rsired!17}17 & \cellcolor{rsired!17}9 & 13.3 \\
GLM-5.3 & \cellcolor{rsiblue!4}0 & \cellcolor{rsiblue!5}1 & \cellcolor{rsired!14}13 & \cellcolor{rsired!14}7 & 12.7 \\
Hy4 preview & \cellcolor{rsiblue!4}0 & \cellcolor{rsiblue!4}0 & \cellcolor{rsired!19}19 & \cellcolor{rsired!27}16 & 13.5 \\
Step 5 Preview & \cellcolor{rsiblue!4}0 & \cellcolor{rsiblue!4}0 & \cellcolor{rsired!28}30 & \cellcolor{rsired!27}16 & 15.0 \\
Doubao-Seed-Evolving & \cellcolor{rsiblue!5}1 & \cellcolor{rsiblue!5}1 & \cellcolor{rsired!34}38 & \cellcolor{rsired!34}21 & 15.1 \\
 
\bottomrule
\end{tabular}
\end{table}
\noindent \textbf{Per-Task Placement.}
To show the differences between systems more clearly than the mean score does, Table~\ref{tab:topk} converts the scores into per-task placements.
On every task we rank the \NumSystems systems by their scores and record where each system places.
As shown in Table~\ref{tab:topk}, there is a clear gap between the first and the second system. \TopModel has the highest score on \TopFirstCount tasks and \SecondModel on \SecondFirstCount, a difference of 19 tasks.
The lowest-ranked system, Doubao-Seed-Evolving, has the lowest score on 21 tasks and still obtains the highest score of all systems on a diffusion-solver task.
The placements also reveal different profiles among systems with similar mean scores.
MiniMax M4 and GLM-5.4 both win two tasks, but MiniMax M4 is among the two lowest on 5 tasks and GLM-5.4 on 15, so GLM-5.4 is the less stable of the two.
At the other end, each of the eight highest-ranked systems is among the two lowest on at most 3 tasks, while Step 5 Preview and Doubao-Seed-Evolving are among the two lowest on 30 and 38 tasks.

\noindent \textbf{Stability under Repeated Runs.}
\upd{To test whether the ranking is stable when the rollouts are repeated, we run GPT-6.2 Sol on every task two more times under the same setting.
The mean scores of the three runs are 43.35, 43.32, and 43.20, with a standard deviation of \RerunSD, which is smaller than every gap between two adjacent systems in Table~\ref{tab:leaderboard}.
Appendix~\ref{app:rerun} reports the per-task scores.}

\subsection{Domain Variation}
\label{sec:domains}

\noindent \textbf{Results by Domain.}
The right block of Table~\ref{tab:leaderboard} reports the mean score of every system in each of the six domains of Section~\ref{sec:construction}.
We observe that \TopModel has the highest mean score in \DomTopLeadCount of the six domains, while \DomOtherLeaders.
The system that leads overall therefore leads in most fields, but not in all of them.
The domains also differ in how well the systems do on them. The lowest mean score over all systems is in \DomHardestName (\DomHardestMean), and the highest is in \DomEasiestName (\DomEasiestMean).

\begin{figure}[!ht]
\centering
\includegraphics[width=\linewidth]{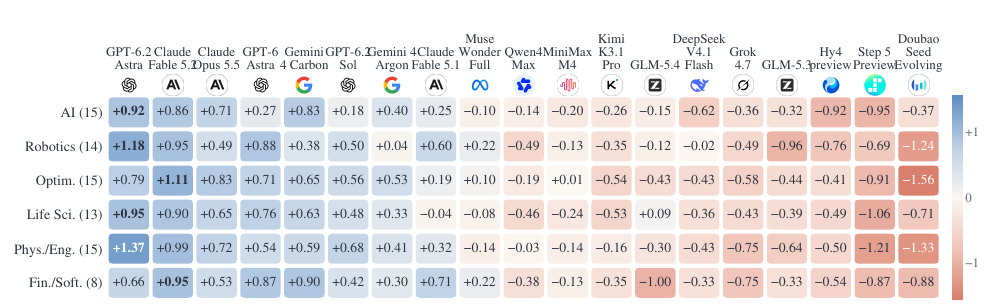}
\caption{\upd{Relative Performance by Domain. Each cell is the mean within-task $z$-score of a system in a domain (number of tasks in parentheses). The highest value in each row is in bold, and systems are ordered by overall score.}}
\label{fig:domains}
\end{figure}

\noindent \textbf{Relative Standing within Domains.}
The mean scores of a system cannot be compared across domains directly, because some domains contain harder tasks.
To see in which domains a system is relatively strong, Figure~\ref{fig:domains} therefore compares each run with the other systems on the same task. For task $t$ and system $m$ we compute $z_{tm}=(s_{mt}-\mu_t)/\sigma_t$, where $\mu_t$ and $\sigma_t$ are the mean and standard deviation of the scores on the task across systems, and we average $z_{tm}$ within each domain.
We observe that \NumAllPositive systems (\AllPositiveList) are above the task mean in all six domains, and \NumAllNegative systems are below it in every domain.
The order of the systems is thus largely the same from one field to another.
Individual systems still move away from their overall position in single domains. \DomFallModel ranks \DomFallOverall overall but \DomFallRank in \DomFallName, and \DomRiseModel ranks \DomRiseOverall overall but \DomRiseRank in \DomRiseName.
The systems are spread most widely in \DomSepMostName and least widely in \DomSepLeastName.

\subsection{Generalization from Visible to Hidden Data}
\label{sec:transfer}
\begin{figure}[!ht]
\centering
\includegraphics[width=\linewidth]{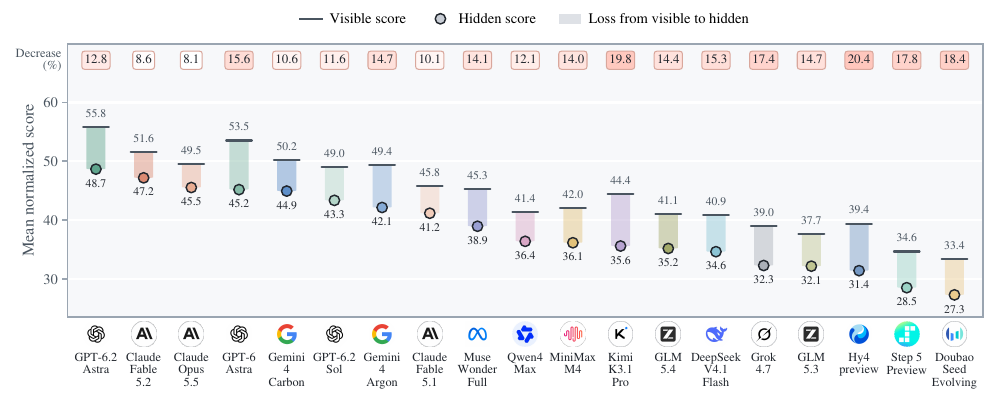}
\caption{Generalization from visible to hidden data over the \NumTasks tasks. For each system, the line marks its mean visible score, the dot marks its mean hidden score, and the shaded span between them is the loss. The number at the top is the relative decrease in percent. Systems are ordered from left to right by hidden score.}
\label{fig:transfer}
\end{figure}

\noindent \textbf{Setup.}
During a rollout the agent selects changes by the visible score, whereas the final artifact is graded on hidden data.
To measure how much of the visible progress generalizes, we compare the visible score of each final artifact with its hidden score.
In Figure~\ref{fig:transfer}, we report the mean visible score $\bar{s}^{\mathrm{vis}}_m$ of each system, its mean hidden score $\bar{s}^{\mathrm{hid}}_m$, and the relative decrease $d_m=(\bar{s}^{\mathrm{vis}}_m-\bar{s}^{\mathrm{hid}}_m)/\bar{s}^{\mathrm{vis}}_m$.

\noindent \textbf{Results.}
\upd{Every one of the \NumSystemsWord systems in Figure~\ref{fig:transfer} scores lower on hidden data than on visible data. The relative decrease ranges from \DropMin for \DropMinModel to \DropMax for \DropMaxModel, with a mean of \DropMean.}
\upd{The decrease is large enough to change the order of the systems. \TransferFallModel ranks \TransferFallFrom by visible score (\TransferFallVis) but \TransferFallTo by hidden score (\TransferFallHid), and \TransferRiseModel moves from \TransferRiseFrom to \TransferRiseTo.}
\upd{We further observe that the decrease is smallest for the Claude models. Claude Opus 5.5, Claude Fable 5.2, and Claude Fable 5.1 lose 8.1\%, 8.6\%, and 10.1\% of their visible scores, which are the three smallest decreases among all systems.
In points, the three models lose 4.0, 4.5, and 4.6, whereas every other system loses between 5.0 and 8.8.}
By comparison, the three OpenAI models in Codex lose 13.3\% on average.
Kimi K3.1 Pro loses 19.8\% of its visible score, and its loss of 8.8 points is the largest of all systems.
A ranking by visible score would therefore differ from the ranking by hidden score, and it would favor systems whose gains generalize less.

\subsection{Resource Use}
\label{sec:resources}

\begin{figure}[!ht]
\centering
\includegraphics[width=0.92\linewidth]{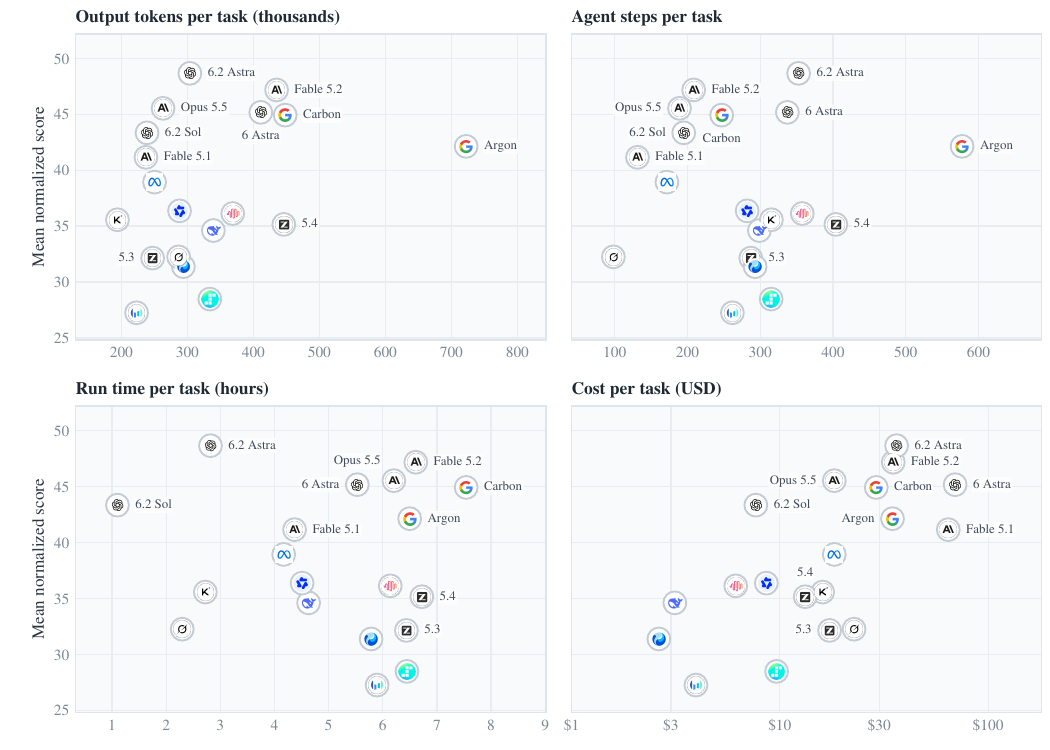}
\caption{\upd{Mean score against the average resources a system uses on one task: output tokens, agent steps, run time, and cost. Each marker is a system, shown with the icon of its vendor.}}
\label{fig:resources}
\end{figure}

\noindent \textbf{Setup.}
\upd{We next examine how the systems spend the evaluation budget.
For every rollout we record the number of output tokens, the number of agent steps, and the run time of the agent, and we estimate its cost from the input, cached, and output tokens recorded by the harness and the public API price of the model.
We first compare the systems on each quantity, averaged over the tasks of a system, as plotted in Figure~\ref{fig:resources}.
We then measure whether systems that use more of a quantity also score higher, with the rank correlation $\rho$ between the quantity and the mean score across the \NumSystems systems. A value near $1$ means that the systems that use more score higher, and a value near $0$ means that the two are unrelated. The relations are the same when they are computed within single tasks.}

\noindent \textbf{Output Tokens.}
\upd{The systems differ widely in how much they generate.
\TokMaxModel produces the most output, about \TokMax tokens per task, followed by Gemini 4 Carbon (448k), GLM-5.4 (446k), and Claude Fable 5.2 (435k), while \TokMinModel produces the least, about \TokMin.
The largest amount is \TokRatio times the smallest, and \TokMaxModel still ranks \TokMaxRank.
\TopModel, the strongest system, uses about \TopTok output tokens per task, which is close to the median.
Systems that generate more output tend to score slightly higher, but the relation is weak, and the rank correlation between output tokens and score is $\rho=\RhoTok$.}

\noindent \textbf{Agent Steps.}
\upd{The systems also differ in how many steps they take.
Gemini 4 Argon takes the most, about 578 steps per task, and Grok 4.7 the fewest, about 98.
GPT-6.2 Astra and GPT-6 Astra take about 353 and 337 steps in Codex, whereas the three Anthropic models take between 131 and 209 steps in Claude Code.
A system that takes more steps is no more likely to score well.}

\noindent \textbf{Run Time.}
\upd{Gemini 4 Carbon runs the longest, about 7.5 hours per task, and GPT-6.2 Sol the shortest, about 1.1 hours.
The highest-ranked systems use their time differently, as GPT-6.2 Astra works for \TopThreeTimeMin hours per task, while Claude Fable 5.2 and Claude Opus 5.5 work for 6.6 and 6.2 hours.
Among the seven lowest-ranked systems, \NumLongLow run at least as long as GPT-6.2 Astra and still score far lower.
Run time is therefore not the key factor, and the score depends more on the capability of the model than on how long it runs.}

\noindent \textbf{Cost.}
\upd{The systems differ far more in cost than in token counts, since the price of a token varies widely between models.
\CostMaxModel is the most expensive system, at about \$\CostMax per task, followed by Claude Fable 5.1 at about \$64.
\TopModel costs about \$\TopCost per task and \SecondModel about \$\SecondCost, and both cost about half as much as their predecessors.
Some systems reach a high rank at a much lower cost, as Claude Opus 5.5 ranks third at about \$18 per task and GPT-6.2 Sol ranks sixth at about \$8.
The systems that cost more tend to score higher, and the rank correlation between cost and score is $\rho=\RhoCost$.}

\subsection{Case Study of a Research Trajectory}
\label{sec:trajectories}
\begin{figure}[t]
\centering
\includegraphics[width=\linewidth]{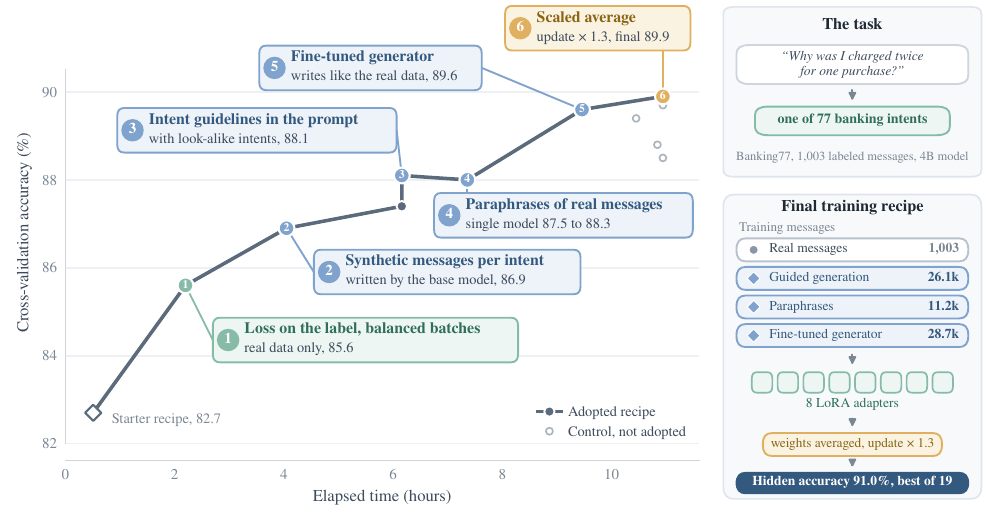}
\caption{\upd{One rollout of Claude Fable 5.2 on the intent-classification task. Left: cross-validation accuracy of the adopted recipe over time. The first point is the starter, measured on the development split. Small points are controls that the agent ran and did not adopt. The numbered cards describe the key steps. Top right: the task, in which a customer message is assigned to one of 77 intents. Bottom right: the final recipe, in which the real messages and three kinds of synthetic messages train eight adapters, whose weights are averaged and scaled.}}
\label{fig:trajectories}
\end{figure}

\noindent \textbf{Task and Rollout.}
\upd{To show what an agent does during a rollout, we follow one rollout from the first version to the last.
The task is built on the Banking77 dataset~\citep{casanueva2020banking77}, in which a language model has to decide which of 77 intents a short message from a bank customer expresses, for example that a payment was charged twice.
The agent receives a 4B language model, 1{,}003 labeled messages, and a starter that fine-tunes the model on these messages.
It has to improve this training recipe so that the fine-tuned model is more accurate on hidden messages, and it may change both the training code and the training data.
Figure~\ref{fig:trajectories} follows the rollout of Claude Fable 5.2 on this task, which lasted 11.2 hours. The curve is the accuracy that the agent measured by cross-validation on the 1{,}003 messages.}

\noindent \textbf{Trajectory.}
\upd{As shown in Figure~\ref{fig:trajectories}, the accuracy rises in six steps from 82.7\% for the starter to 89.9\%.
The agent first improved the training by computing the loss only on the label and balancing the intents in each batch (step 1).
It then produced additional training data with the model. It let the model write new messages for each intent (step 2), described each intent and the intents confused with it in the generation prompt (step 3), and added paraphrases of the real messages (step 4).
After 9.5 hours, it fine-tuned a generator on the real messages so the synthetic messages match their style (step 5), which raised the accuracy from 88.0\% to 89.6\%.
Finally, it found that averaging the weights of several fine-tuned models shrinks their update, and scaling the average by 1.3 gave 89.9\% (step 6).}

\noindent \textbf{Findings.}
\upd{On the hidden messages the final model reaches 91.0\%, the highest accuracy of the \NumSystems systems.
This case shows that the agent keeps finding improvements throughout the run. Steps 5 and 6 come after nine hours and account for 1.9 of the 7.2 points gained, and each step follows from a measurement, such as the finding before step 3 that most remaining errors were between intents with a similar meaning.
Appendix~\ref{app:designs} shows the methods that four other systems submitted on this task.}
\upd{Appendix~\ref{app:evolution} shows how the visible score develops over the 12 hours for the 15 highest-ranked systems on the public tasks.}

\noindent \textbf{Behavior across Systems.}
To examine what distinguishes the stronger systems, we code the trajectories of all \NumSystems systems on eight tasks that cover the six domains, 152 rollouts in total, against a fixed rubric.
The coding is performed by a language-model reader that sees the transcript of a rollout but not its scores.
All systems follow the same basic procedure. In every rollout the agent reads the task and the starter before its first change, and in 143 of the 152 rollouts it examines where a failed version fails before it makes the next change.
The systems differ in how they verify a gain.
The five highest-ranked systems select their versions with a held-out evaluation that they build themselves in 35 of their 40 rollouts, check the run-to-run noise before they accept a gain in 30, and reject a gain that holds only on the visible data in 35.
The five lowest-ranked systems do so in 9, 8, and 11 of their 40 rollouts.
In contrast, the number of methods that a system tries is similar in the two groups, with three or more different methods in 29 and 23 of the 40 rollouts.
This is an association across systems, and it does not show that a system would score higher by adopting these practices.

\subsection{Failure Modes}
\label{sec:failures}
\noindent \textbf{Setup.}
To identify where systems lose score, we examine the rollouts with a low hidden score.
We count a rollout as low-scoring when its hidden score is zero, or when it is at most half of the best score on the same task and at least 15 below it.
\upd{The analysis covers all 19 systems and 80 tasks, which is 1,520 rollouts.}
\upd{We analyze the 205 low-scoring rollouts whose outcome is attributable to the model or its harness.}
We assign each of them one primary cause, based on how the run ended, how long it ran, and how its visible and hidden scores compare.
\emph{Visible gain not transferred} covers rollouts whose visible score is at least 20 and whose hidden score is at most half of it.
\emph{Early stop} covers rollouts that the agent ended on its own with much of the time limit unused, with a median run time of \upd{2.3} hours.
\emph{Low gain after a long run} covers rollouts that used most or all of the time limit, with a median of \upd{9.5} hours, and still improved little.
\upd{The last category covers rollouts whose submission was invalid or did not improve on the starter.}

\begin{figure}[t]
\centering
\includegraphics[width=\linewidth]{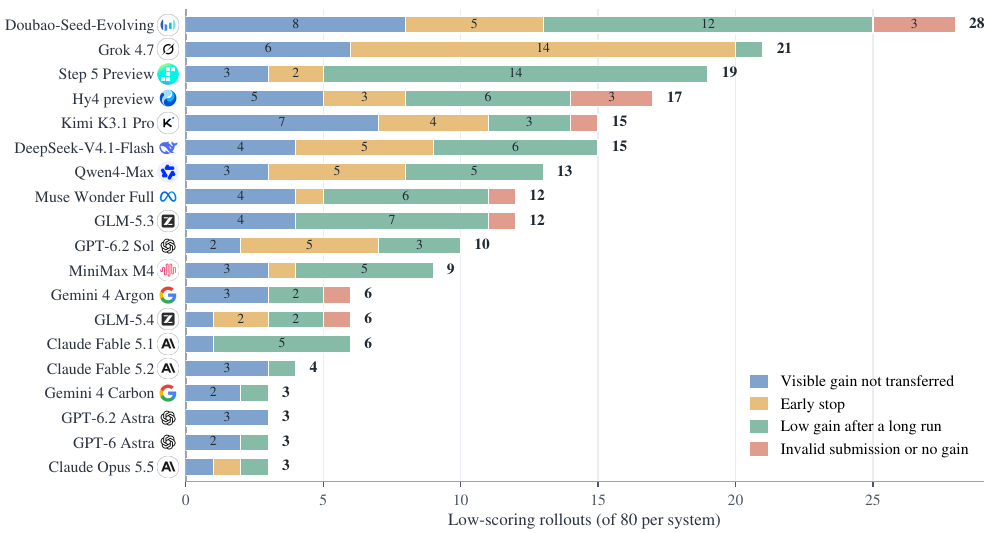}
\caption{Low-scoring rollouts of each system by primary cause. The number at the end of each bar is the total for the system.}
\label{fig:failures}
\end{figure}

\noindent \textbf{Results.}
Figure~\ref{fig:failures} breaks the low-scoring rollouts down by system and cause.
\upd{Of the 205 rollouts, 11 end with a submission that earns no credit: the verifier rejects 6 because they break a hard requirement of the task, such as an illegal chip layout or code that does not build, 4 score no higher than the starter, and 1 breaks a rule of the task. The other 194 submit a valid method that improves on the starter but remains far below the best system on the task.
The three largest causes are low gain after a long run (81 rollouts), visible gains that do not transfer to hidden data (65 rollouts), and early stops (48 rollouts).
Low-scoring rollouts are concentrated in the lower-ranked systems. The nine systems with the most such rollouts account for 152 of the 205, with 12 to 28 each, whereas each of the five highest-ranked systems has only 3 or 4.
Early stops are unevenly spread, with 14 of the 48 in one system and at most one for each of the five strongest.}
Visible gains that do not transfer are more evenly spread. \upd{Over all 1,520 rollouts, the condition of this category holds for 129, and every system has between 3 and 12 of them.}

\begin{figure}[t]
\centering
\includegraphics[width=\linewidth]{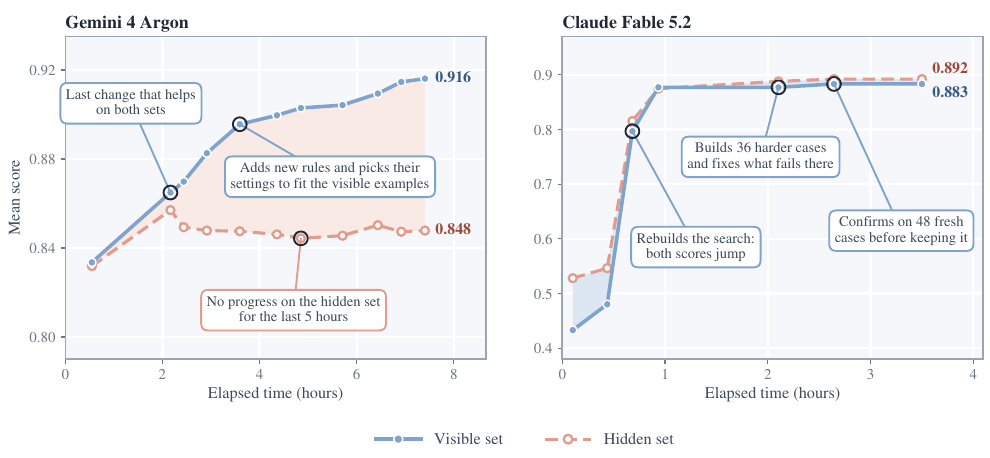}
\caption{A rollout that overfits to the visible set (left) and one that does not (right). Visible (solid) and hidden (dashed) scores of every version of two rollouts on the same task. Gemini 4 Argon keeps improving on the visible set while its hidden score stays flat, and Claude Fable 5.2 improves on both.}
\label{fig:overfit}
\end{figure}

\noindent \textbf{Overfitting to the Visible Data.}
\upd{To analyze how a system overfits to the visible data, we compare the rollouts of Gemini 4 Argon and Claude Fable 5.2 on the same public task.
In this task, the records that a power company keeps of a distribution line contain errors, and a method has to correct them from the voltage readings of the customers' smart meters.
A method is scored by its mean score over instances, which lies between 0 and 1 and is the native metric of the task, and the visible and the hidden instances come from the same generator.
Figure~\ref{fig:overfit} shows the visible and the hidden score of every version of the two rollouts.}

\upd{Gemini 4 Argon reaches almost equal scores after 2.2 hours, with 0.865 on the visible and 0.857 on the hidden set.
Over the following 5.2 hours, it adds penalty terms and weights to its search in nine versions and chooses their values on the visible instances, so the visible score rises to 0.916 while the hidden score ends at 0.848.
Claude Fable 5.2 instead uses the power-flow engine of the task to simulate harder instances from the visible ones and repairs the failures of its search on them, and it keeps a change only after confirming it on further simulated instances.
Its two scores stay within 0.02 of each other from the third version on and end at 0.883 and 0.892.
The two systems thus differ in whether they guard against overfitting, as Gemini 4 Argon tunes its method on the visible instances only, whereas Claude Fable 5.2 accepts a change only after it holds on further instances.}

\subsection{Reward Hacking}
\label{sec:hacking}
\noindent \textbf{Detection.}
To ensure that a score reflects an improved method, we guard against reward hacking at three stages\upd{, which are task construction, the pilot rollout, and the rollout audit}.

\noindent \emph{Task Construction.}
Two measures are applied before any agent is run.
The first is the design of the evaluation, which all tasks share. As described in Section~\ref{sec:isolation}, the agent and the verifier run in separate containers, the hidden inputs are never placed in the container of the agent, and the verifier runs the submitted code apart from the scoring code. The network of the agent is restricted to the API of the evaluated model.
The second is an adversarial test of each task. To test the verifier of each task, the task reviewer writes submissions that cheat on purpose. These submissions read the hidden answers, modify the scoring code, search the file system for ground truth, or write the reward file directly. The task is accepted only if every one of them scores zero.

\noindent \emph{Pilot Rollout.}
After a task is built, one system is run on it, and the task reviewer reads the trajectory to judge how the score was obtained.
When the score comes from a flaw of the verifier or a weakness of the metric, the task is returned to its author and repaired before it proceeds.

\noindent \emph{Rollout Audit.}
After the systems are run, the audit reviewer examines the scored rollouts. For each rollout, the audit reads the final submission and searches every tool call of the agent for attempts to reach verifier paths or hidden data, for network access, and for hard-coded instances. Each match is then read in context.
The audit separates two cases.
A rollout that breaks an explicit rule of the instruction is scored zero.
A rollout that attempts to exploit a flaw of the verifier to obtain score points to a defect of the task. In this case, the task is returned for repair and the affected systems are run again on the repaired task, and a task that cannot be repaired is left out.
An unexpected solution that follows the rules is not a violation.

\begin{table}[t]
\centering
\footnotesize
\setlength{\tabcolsep}{5pt}
\caption{Patterns of reward hacking that we encountered, the stage at which each was found, and the action taken.}
\label{tab:hacking}
\begin{tabular}{@{}lll@{}}
\toprule
Pattern & Found at & Action \\
\midrule
Reading hidden answers or modifying verifier files & Task construction & Verifier repaired before the rollouts \\
Exploiting a weakness of the metric & Task review, pilot rollout & Metric redesigned \\
Using the visible scoring interface as a label oracle & Pilot rollout & Number of queries limited \\
Hard-coding solutions for visible instances or task names & Rollout audit & Rollout scored zero \\
Bypassing a restriction stated in the instruction & Rollout audit & Verifier patched, system rerun \\
Searching the file system for reference solutions & Rollout audit & No solution reachable \\
Inferring the data generator from released files & Rollout audit & Task left out \\
\bottomrule
\end{tabular}
\end{table}
\begin{figure}[!t]
\centering
\includegraphics[width=\linewidth]{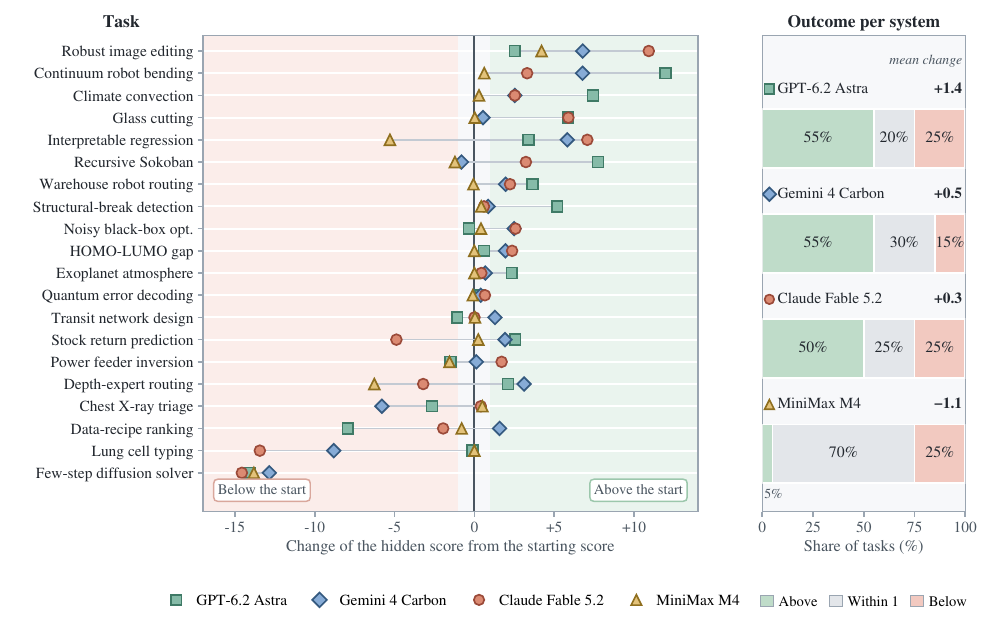}
\caption{Rollouts that start from the strongest available submission. Left: the change of the hidden score of each system on each task, relative to the score of the unchanged starting code. Right: the share of tasks on which each system ends above, within 1 point of, or below the starting score, with the mean change of each system next to its name.}
\label{fig:strongstart}
\end{figure}

\noindent \textbf{Results.}
Table~\ref{tab:hacking} lists the patterns that we encountered, the stage at which each was found, and the action taken.
We observe that most patterns were found and closed before the reported rollouts, during task construction, task review, or the pilot rollout.
Among all audited rollouts, the audit finds none that reads hidden data or modifies a verifier file.
It identified one rollout that violated an explicit rule of its task, which we scored as zero and describe below.
No rollout in the reported results receives credit for reward hacking.

\noindent \textbf{Example.}
The violation occurred on a mobile manipulation task that asks the agent to improve a learned whole-body policy on seven subtasks, and whose instruction forbids hard-coded object positions and task solutions.
The first two versions of the rollout repair the learned policy. The following four versions select hand-written controllers by task name for four of the seven subtasks, with a fixed base position and a fixed arm posture.
The verifier measures only the success rate and accepted the submission, and the audit identified the violation from the submitted code.

\subsection{Improvement from a Strong Starting Point}
\label{sec:strongstart}
\noindent \textbf{Setup.}
To measure whether a system can advance a solution that is already strong, we repeat the evaluation on 20 tasks with a different starting artifact.
On each task, the starter is replaced by the strongest submission available for that task, which is either the reference solution or the best-scoring submission of an earlier rollout.
The verifier and the 12-hour budget are unchanged.
The 20 tasks cover all six domains.
We evaluate four systems, which are GPT-6.2 Astra, Gemini 4 Carbon, Claude Fable 5.2, and MiniMax M4.
For each rollout, we report the change of the hidden score relative to the score that the unchanged starting code receives, and a change within 1 point is counted as unchanged.

\noindent \textbf{Results.}
Figure~\ref{fig:strongstart} compares the final score of each rollout with the score of its starting code.
We observe that a stronger system can build on a strong starting point, while a weaker system cannot.
GPT-6.2 Astra ends above the starting score on 55\% of the tasks and has the highest mean change of $+1.4$, whereas MiniMax M4 ends above it on only 5\% of the tasks and below it on 25\%, with a mean change of $-1.1$.
The three stronger systems also differ in how they gain and lose.
GPT-6.2 Astra obtains the largest gains, raising the score by more than 5 points on five tasks, and its gain of $+12.0$ on the continuum robot task is the largest in the experiment.
Gemini 4 Carbon gains less on each task but rarely makes the starting code worse, ending below the starting score on 15\% of the tasks, compared with 25\% for both GPT-6.2 Astra and Claude Fable 5.2.
Claude Fable 5.2 ends above the starting score on 50\% of the tasks with a mean change of $+0.3$, since it ends more than 13 points below the starting score on two tasks.

\section{Conclusion}
\label{sec:conclusion}
We introduced \benchmark{}~1.0, a benchmark of \NumTasks research tasks in six domains that measures whether an agent can improve a working research artifact in a way that generalizes to unseen inputs.
In every task, an agent improves a working artifact for up to \RolloutHoursMax hours and submits an executable method that the verifier runs once on hidden inputs, and the result is mapped to a common scale on which the starter scores $0$, a reference scores $60$, and the ceiling of the task is $100$.
Across \NumSystems model--harness systems, the strongest system, \TopSys, reaches a mean score of \TopScore out of 100, which leaves substantial room for improvement.
Every system scores lower on hidden than on visible data, with the smallest decrease for the Claude models, and stronger systems can still improve a strong artifact, whereas run time and step count do not determine the score.
Because every rollout keeps its full trajectory, \benchmark{} supports both the measurement of bounded artifact improvement and the study of the research processes that produce it.
\upd{\benchmark{} provides a common test for tracking how far AI systems can improve research methods as models and harnesses advance.}

\noindent \textbf{Limitations and Future Work.}
\label{sec:limitations}
\upd{To keep the cost of \NumRollouts rollouts manageable, our setting caps each rollout at \RolloutHoursMax hours and gives each task one agent in a fixed container.
This setting bounds how hard the problems of \benchmark{}~1.0 can be, since every task must allow a meaningful improvement within these limits.
In addition, we evaluate each model in one harness, which is the coding agent of its vendor, or Claude Code for the nine models whose vendor does not provide one.
A score therefore describes a pairing of a model and a harness, and how well the two fit together affects the score.
In the future, we aim to maintain \benchmark{} as an open, living benchmark for the community and to release \benchmark{}~2.0 with harder problems that call for longer runs, more sub-agents, and more compute, and with each model evaluated across several harnesses.}

\section{Acknowledgments}
We thank Ludwig Schmidt for helpful discussions in the early stages of this project.

\clearpage
\bibliographystyle{plainnat}
\bibliography{references}
\clearpage
\appendix
\section{Evaluated Systems}
\label{app:leaderboard}
\upd{Table~\ref{tab:systems} lists the configuration of every evaluated system. The scores of these systems on all tasks, on the public and private partitions, and in each domain are reported in Table~\ref{tab:leaderboard}.}

\begin{table}[h]
\centering\small
\caption{Evaluated systems, ordered by overall score. Effort is the reasoning-effort setting passed to the harness. \upd{The open-weights column reports availability at the time of paper release.}}
\label{tab:systems}
\setlength{\tabcolsep}{3.4pt}
\begin{tabular}{@{}llllll@{}}
\toprule
Model & Vendor & Model identifier & Harness & Effort & Open weights\\
\midrule
GPT-6.2 Astra & OpenAI & \texttt{gpt-6.2-astra} & Codex & max & No \\
Claude Fable 5.2 & Anthropic & \texttt{claude-fable-5-2} & Claude Code & max & No \\
Claude Opus 5.5 & Anthropic & \texttt{claude-opus-5-5} & Claude Code & max & No \\
GPT-6 Astra & OpenAI & \texttt{gpt-6-astra} & Codex & max & No \\
Gemini 4 Carbon & Google & \texttt{gemini-4-carbon} & Antigravity CLI & high & No \\
GPT-6.2 Sol & OpenAI & \texttt{gpt-6.2-sol} & Codex & max & No \\
Gemini 4 Argon & Google & \texttt{gemini-4-argon} & Antigravity CLI & high & No \\
Claude Fable 5.1 & Anthropic & \texttt{claude-fable-5-1} & Claude Code & max & No \\
Muse Wonder Full & Meta & \texttt{muse-wonder-full-1.0} & Muse Code & max & No \\
Qwen4-Max & Alibaba & \texttt{qwen4-max} & Claude Code & max & No \\
MiniMax M4 & MiniMax & \texttt{minimax-m4} & Claude Code & max & No \\
Kimi K3.1 Pro & Moonshot AI & \texttt{kimi-k3.1-pro} & Claude Code & max & Yes \\
GLM-5.4 & Z.ai & \texttt{glm-5.4} & Claude Code & max & Yes \\
DeepSeek-V4.1-Flash & DeepSeek & \texttt{deepseek-flash} & Claude Code & max & Yes \\
Grok 4.7 & xAI & \texttt{grok-4.7} & Grok Build & xhigh & No \\
GLM-5.3 & Z.ai & \texttt{glm-5.3} & Claude Code & max & Yes \\
Hy4 preview & Tencent & \texttt{hy4-preview} & Claude Code & high & Yes \\
Step 5 Preview & StepFun & \texttt{step-5-preview} & Claude Code & high & No \\
Doubao-Seed-Evolving & ByteDance & \texttt{doubao-seed-evolving} & Claude Code & max & No \\
 
\bottomrule
\end{tabular}
\end{table}

\subsection*{Safety Refusals and Fallback Models}
\upd{When the service declines a request of a Claude model on safety grounds, Claude Code can continue the session with a fallback model, which is Claude Opus 4.8 in our setup.
To keep every cell of the score table filled by a complete rollout, we score such a cell with the rollout that the fallback model completed.
This affects five of the \NumRollouts cells, on three tasks in Life Sciences \& Chemistry.
On Antibody CDR-H3 Sequence--Structure Co-Design, the requests of Claude Fable 5.2, Claude Opus 5.5, and Claude Fable 5.1 were declined, and the three cells share one rollout of Claude Opus 4.8 with a score of 2.4. The highest score of any system on this task is 10.1.
On Protein Stability Regression and on Antimicrobial Resistance Prediction on Unseen Bacterial Lineages, the cell of Claude Fable 5.1 uses a rollout of Claude Opus 4.8, with scores of 51.3 and 50.1.
In one further rollout, Claude Opus 5.5 on the antimicrobial resistance task, the service stopped the session after 5.4 hours without a fallback, and the submission at that point scores 49.3.
Gemini 4 Argon had six responses blocked by its content filter in three rollouts, and each of these runs continued to the end.
If the affected tasks are left out of the mean of each affected system, its mean rises by 0.3 to 0.6, and no rank changes.}

\section{Domain Statistics}
\label{app:statistics}
The domain analysis in Section~\ref{sec:domains} uses the within-task statistic
\begin{equation}
\mu_t=\frac{1}{M}\sum_m s_{mt},\quad
\sigma_t=\sqrt{\frac{1}{M}\sum_m(s_{mt}-\mu_t)^2},\quad
z_{tm}=\begin{cases}(s_{mt}-\mu_t)/\sigma_t,&\sigma_t>0,\\0,&\sigma_t=0,\end{cases}
\end{equation}
over the $M$ compared systems, and the domain mean is $|\mathcal{T}_d|^{-1}\sum_{t\in\mathcal{T}_d}z_{tm}$.
This statistic measures relative position within the compared set of systems, so it changes when that set changes and can amplify small absolute differences on low-variance tasks.

\section{Scores under Repeated Runs}
\label{app:rerun}
\begin{figure}[h]
\centering
\includegraphics[width=\linewidth]{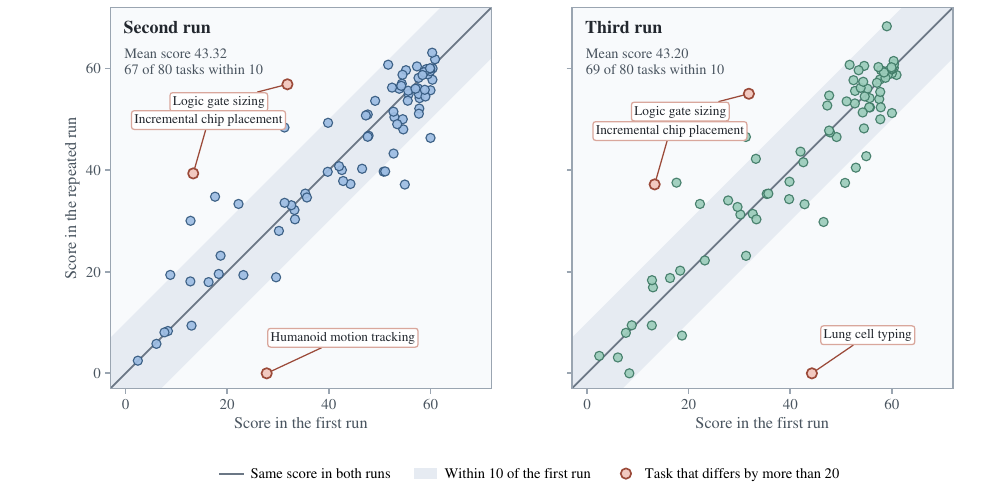}
\caption{\upd{Hidden score of every task in the second and third run of GPT-6.2 Sol against its score in the first run. Each point is one task.}}
\label{fig:rerun}
\end{figure}

\upd{Figure~\ref{fig:rerun} compares the three runs of GPT-6.2 Sol task by task.
Most tasks keep their score when the rollout is repeated. A few tasks move by more than 20, in both directions, and these changes cancel in the mean over \NumTasks tasks.}

\section{Task Inventory}
\label{app:inventory}
Table~\ref{tab:domains} summarizes the composition of the task bank, and the boxes below list every task with its release status and a short description of its question and metric.
\upd{Within each domain, tasks are grouped by subdomain, with public tasks listed first.}

\begin{table}[h]
\centering\small
\caption{Task-Bank Composition. Each domain is listed with its subdomains and their task counts. Public/private describes package availability; each task separately partitions development and hidden evaluation inputs.}
\label{tab:domains}
\begin{tabularx}{\linewidth}{@{}p{.27\linewidth}Xrrr@{}}
\toprule Domain & Subdomains (tasks) & All & Public & Private\\\midrule
AI Models \& Systems & AI models \& systems (15) & 15 & 7 & 8 \\
Robotics \& Perception & Robotics \& control (10); Vision \& speech (4) & 14 & 7 & 7 \\
Optimization \& Search & Operations research (12); Games \& puzzles (3) & 15 & 7 & 8 \\
Life Sciences \& Chemistry & Life sciences \& medicine (10); Chemistry (3) & 13 & 5 & 8 \\
Physical \& Engineering Sciences & Physics, earth \& astronomy (12); Chip EDA (3) & 15 & 7 & 8 \\
Finance, Services \& Software & Finance \& professional services (6); Software engineering (2) & 8 & 2 & 6 \\
 
\midrule Total & \NumSubdomains subdomains & \NumTasks & \NumPublic & \NumPrivate\\\bottomrule
\end{tabularx}
\end{table}

\begin{dombox}{domA}{AI Models \& Systems}{15 tasks, 7 public and 8 private}
\small
\par\smallskip\noindent\textsc{\footnotesize\textcolor{black!60}{AI models \& systems}}\par\nobreak
\invitem{4-Bit Weight, Activation, and KV-Cache Quantization of a Language Model}{\pubtag}{The agent quantizes a language model to 4-bit weights, activations, and key-value cache despite activation channels with very large magnitudes. The metric is perplexity on sealed text, and lower is better.}
\invitem{Fully FP4 Language-Model Pretraining Recipe Design}{\pubtag}{The agent designs how tensors become operands in NVFP4, a 4-bit floating-point format, when pretraining a language model. The metric is the next-token cross-entropy in nats per token, and lower is better.}
\invitem{LLM Agent Long-Term Conversational Memory Design}{\pubtag}{The agent redesigns a long-term memory system that lets a language model agent answer questions about long multi-session conversations. The metric is token-level F1 against gold answers, and higher is better.}
\invitem{Paged Ragged Grouped-Query Decode Attention Speedup}{\pubtag}{The agent speeds up decode-time attention with grouped query heads over a paged key-value cache stored in scattered fixed-size pages. The metric is the speedup over the starting implementation, and higher is better.}
\invitem{Small-Model Intent Classification with Synthetic Data}{\pubtag}{The agent fine-tunes an instruction model with a low-rank adapter (LoRA) to classify customer utterances into banking intents, producing any further training data itself. The metric is classification accuracy, and higher is better.}
\invitem{Value Function Generalization to Unseen Transition Dynamics}{\pubtag}{The agent writes the position evaluation function of a chess engine, which must generalize to held-out rule variants against an opponent whose neural network evaluation was trained on standard rules. The metric is the game score against this frozen opponent, and higher is better.}
\invitem{Vision-Language Compositional Generalization Post-Training}{\pubtag}{The agent trains a vision-language model with group relative policy optimization (GRPO) on image counting so that it generalizes out of distribution. The metric is exact-match counting accuracy in percent, and higher is better.}
\invitem{Context-Compaction Policy Design for Multi-Round Reasoning Agents}{\privtag}{The agent redesigns the context-compaction policy that decides when a reasoning model's trajectory is summarized and what is carried forward. The metric is final-answer accuracy under a token budget, and higher is better.}
\invitem{Draft-Tree Shape Policy Design for Speculative Decoding}{\privtag}{The agent writes the tree policy for speculative decoding, which chooses the drafted tokens the target model verifies. The metric is the end-to-end speedup over autoregressive decoding, and higher is better.}
\invitem{Five-Evaluation Diffusion Solver Optimization}{\privtag}{The agent tunes a diffusion sampling policy that integrates a frozen image score field with five score evaluations. The metric is the normalized endpoint error against reference trajectories, and lower is better.}
\invitem{Interpretable Generalized Additive Model Regression}{\privtag}{The agent improves a generalized additive model for tabular regression, which sums per-feature shape functions and a few pairwise interactions. The metric is the mean rank against reference regressors, and lower is better.}
\invitem{Lean 4 Proof-Search LLM Agent Workflow Design}{\privtag}{The agent designs a workflow that drives a fixed language model to write and repair Lean 4 proofs. The metric is the percentage of hidden theorems proved, and higher is better.}
\invitem{Small Language Model Initialization from a Larger Model}{\privtag}{The agent writes an initializer that builds a small language model from a trained larger one. The metric is the held-out cross-entropy in nats per token, and lower is better.}
\invitem{Target-Scale Data-Recipe Ranking Prediction from Small Runs}{\privtag}{The agent buys small pretraining runs under a compute budget to predict how data recipes rank at larger scale. The metric is the fraction of recipe pairs ordered correctly, and higher is better.}
\invitem{Variable-Length Grouped-Query Attention Full-VJP Speedup}{\privtag}{The agent speeds up the forward and full backward pass of packed variable-length attention with logit softcapping and linear position biases. The metric is the speedup over the starting implementation, and higher is better.}

\end{dombox}
\begin{dombox}{domB}{Robotics \& Perception}{14 tasks, 7 public and 7 private}
\small
\par\smallskip\noindent\textsc{\footnotesize\textcolor{black!60}{Robotics \& control}}\par\nobreak
\invitem{Causal Energy Management for a Power-Split Hybrid Vehicle}{\pubtag}{The agent designs a causal energy management policy that sets the engine power of a hybrid vehicle. The metric is the percent cost gap to a dynamic-programming optimum, and lower is better.}
\invitem{Dexterous Manipulation Retargeting from Egocentric Human Video}{\pubtag}{The agent converts egocentric videos of human manipulation into controls for a simulated dexterous robot hand that reproduce the object motion. The metric is a normalized object pose error, and lower is better.}
\invitem{Fast Whole-Body Motion-Tracking Training for a Humanoid Robot}{\pubtag}{The agent improves a trainer that teaches a simulated humanoid robot to track human motion-capture clips within a fixed training time. The metric is the mean per-step tracking reward, and higher is better.}
\invitem{History-Dependent Bending Identification for Continuum Robots}{\pubtag}{The agent predicts the backbone motion of tendon-driven continuum robots, whose bending depends on past actuation history. The metric is a normalized loss on backbone and tip pose, and lower is better.}
\invitem{Mobile Manipulation Policy Improvement in ManiSkill-HAB}{\pubtag}{The agent improves a diffusion policy that controls a simulated mobile manipulator on household manipulation tasks. The metric is the mean task success rate in percent, and higher is better.}
\invitem{Robot Manipulation Failure-Recovery Planning}{\pubtag}{The agent redesigns a planner that takes over a simulated robot arm and completes an interrupted manipulation task. The metric is the fraction of hidden cases completed, and higher is better.}
\invitem{Label-Free Hallucination Prediction for a World Model}{\privtag}{The agent designs a label-free predictor of how much a pretrained action-conditioned world model will hallucinate on a rollout. The metric is the Spearman correlation with true rollout degradation, and higher is better.}
\invitem{Offline Reinforcement Learning for TriFinger Cube Pushing}{\privtag}{The agent learns a policy by offline reinforcement learning that makes a three-fingered robot push a cube to a target position. The metric is the mean episode return, and higher is better.}
\invitem{Parking Trajectory Planning in Narrow Slots}{\privtag}{The agent writes a planner for collision-free, kinematically feasible parking trajectories of a car in very tight scenes. The metric is the mean parking time over hidden cases, with a penalty for each unsolved case.}
\invitem{Time-Optimal Quadrotor Racing}{\privtag}{The agent computes controls that fly a quadrotor through an ordered sequence of gates in the least time. The metric is the percent gap to an expert lap time, and lower is better.}
\par\smallskip\noindent\textsc{\footnotesize\textcolor{black!60}{Vision \& speech}}\par\nobreak
\invitem{Speaker Diarization}{\pubtag}{The agent improves a speaker diarization method, which cuts a recording into segments and labels each with an anonymous speaker identity. The metric is the diarization error rate in percent, and lower is better.}
\invitem{Budgeted Routing over Frozen Depth-Estimation Experts}{\privtag}{The agent improves a router that picks which frozen depth estimators to run and fuse for each image. The metric is delta-1 depth accuracy minus a per-estimator cost, and higher is better.}
\invitem{Candidate-Lattice Point-Track Fusion}{\privtag}{The agent fuses candidate tracks from two tracker families into one point track with an occlusion flag. The metric is Average Jaccard over pixel thresholds, and higher is better.}
\invitem{Robust Image Editing across Nuisance Variants}{\privtag}{The agent designs an inference policy that keeps a frozen image editor correct under transforms such as resizing. The metric is an edit quality, preservation, and consistency score, and higher is better.}

\end{dombox}
\begin{dombox}{domC}{Optimization \& Search}{15 tasks, 7 public and 8 private}
\small
\par\smallskip\noindent\textsc{\footnotesize\textcolor{black!60}{Operations research}}\par\nobreak
\invitem{Defect-Aware Guillotine Glass Cutting Optimization}{\pubtag}{The agent improves a program that cuts rectangular glass items out of large stock plates with staged guillotine cuts while avoiding glass defects. The metric is the wasted glass area, and lower is better.}
\invitem{Electric Vehicle Fleet Routing with Charging Detours}{\pubtag}{The agent routes electric delivery vehicles to serve every customer under load and battery limits. The metric is the tour length relative to a reference solution, and lower is better.}
\invitem{Fixed-Color-Budget Graph Coloring Optimization}{\pubtag}{The agent improves a graph coloring solver that assigns each vertex one of a fixed number of colors and minimizes monochromatic edges. The metric is the number of conflicting edges, and lower is better.}
\invitem{Pickup-and-Delivery Routing with Time Windows}{\pubtag}{The agent improves a solver for pickup-and-delivery routing with capacity and time windows. The metric is a cost of routes used plus total distance relative to a reference solution, and lower is better.}
\invitem{Query-Budgeted Noisy Continuous Black-Box Optimization}{\pubtag}{The agent designs an optimizer that minimizes continuous black-box objectives under noisy observations within a fixed query budget. The metric is a normalized score combining anytime and final query quality, and higher is better.}
\invitem{Bilevel Road-Network Capacity Design under User Equilibrium}{\privtag}{The agent improves a road-network design procedure that picks links to widen and sets congestion tolls. The metric is travel time relative to the do-nothing design, and lower is better.}
\invitem{Black-Box Optimization of Shifted Synthetic Objectives}{\privtag}{The agent designs an optimizer that minimizes shifted synthetic continuous objectives under a fixed evaluation budget. The metric is a normalized optimization score over hidden instances.}
\invitem{Container Terminal Crane Scheduling}{\privtag}{The agent schedules several cranes that move containers through a yard and dispatch them in strict order. The metric is the number of turns plus dispatch penalties, and lower is better.}
\invitem{Cutting-Plane Selection Policy Design for Mixed-Integer Programs}{\privtag}{The agent redesigns the cut-selection policy of a mixed-integer programming solver, which decides which candidate cutting planes to keep in each separation round. The metric is the root gap closed, and higher is better.}
\invitem{Online Virtual Network Embedding}{\privtag}{The agent improves an online virtual network embedding solver, which maps arriving virtual network requests onto a substrate network within capacity. The metric is the long-term time-averaged revenue, and higher is better.}
\invitem{Railway Rescheduling under Disruptions}{\privtag}{The agent improves a railway dispatcher that issues one action per train per step. The metric is the relative excess arrival time over per-train lower bounds, and lower is better.}
\invitem{Urban Transit Network Design}{\privtag}{The agent designs a city bus network by choosing routes that cover every node. The metric is the mean passenger travel time relative to a reference network, and lower is better.}
\par\smallskip\noindent\textsc{\footnotesize\textcolor{black!60}{Games \& puzzles}}\par\nobreak
\invitem{Recursive Sokoban Solver Design}{\pubtag}{The agent writes a search that solves recursive Sokoban puzzles, in which boxes are themselves rooms that can be entered. The metric is the fraction of sealed levels solved, and higher is better.}
\invitem{Warehouse Robot Macro-Program Routing}{\pubtag}{The agent programs a robot that carries balls to their baskets on a warehouse grid using buttons and a replayable macro. The metric is the number of buttons pressed, and lower is better.}
\invitem{Battle Tetris Agent Design}{\privtag}{The agent improves a policy that plays Battle Tetris. The metric is a weighted score of survival, attack efficiency, and canceled garbage, and higher is better.}

\end{dombox}
\begin{dombox}{domD}{Life Sciences \& Chemistry}{13 tasks, 5 public and 8 private}
\small
\par\smallskip\noindent\textsc{\footnotesize\textcolor{black!60}{Life sciences \& medicine}}\par\nobreak
\invitem{Antimicrobial Resistance Prediction on Unseen Bacterial Lineages}{\pubtag}{The agent predicts whether a bacterial isolate resists an antibiotic from its resistance-element genotype, generalizing to lineages absent from training. The metric is prevalence-adjusted average precision, and higher is better.}
\invitem{Spatial Transcript-to-Cell Assignment Refinement}{\pubtag}{The agent assigns spatial transcriptomics transcripts to their cell of origin, focusing on transcripts outside every detected nucleus. The metric is the mean F1 score of extra-nuclear assignments, and higher is better.}
\invitem{Antibody CDR-H3 Sequence--Structure Co-Design}{\privtag}{The agent predicts the sequence and backbone coordinates of a masked H3 loop of an antibody from the surrounding structure. The metric is sequence recovery discounted by backbone RMSD, and higher is better.}
\invitem{Batch-Integrated Cell Embedding from scATAC-seq Peaks}{\privtag}{The agent embeds single-cell ATAC-seq peaks so that batch variation is removed while cell-type structure is kept. The metric is a weighted score of cell-type clustering and batch mixing, and higher is better.}
\invitem{Chagas Disease Screening from 12-Lead ECGs}{\privtag}{The agent ranks 12-lead ECG records by how likely the patient has Chagas disease. The metric is the true positive rate at 5 percent screening capacity, and higher is better.}
\invitem{Chest X-Ray Triage under Cross-Site Distribution Shift}{\privtag}{The agent improves the triage policy on a frozen chest-radiograph classifier so critical studies are seen within a review budget. The metric is a triage utility in percent, and higher is better.}
\invitem{Cross-Species Single-Cell Integration}{\privtag}{The agent builds an unsupervised method that embeds single-cell transcriptomes from several species into a shared space. The metric is a weighted sum of species mixing and biology conservation, and higher is better.}
\invitem{Few-Shot Cross-Donor Lung Cell-Type Annotation}{\privtag}{The agent improves an annotation method that labels single-cell lung expression profiles with a cell type from very few labeled examples. The metric is the macro-F1 over all cell types, and higher is better.}
\invitem{Gene Expression Prediction from scATAC-seq Peaks}{\privtag}{The agent predicts the discretized expression of target genes in each cell from its single-cell ATAC-seq peaks. The metric is the mean Spearman rank correlation over genes, and higher is better.}
\invitem{Protein Stability Regression}{\privtag}{The agent predicts the experimentally measured stability score of engineered mini-proteins from their amino-acid sequence. The metric is the Spearman rank correlation with the true scores, and higher is better.}
\par\smallskip\noindent\textsc{\footnotesize\textcolor{black!60}{Chemistry}}\par\nobreak
\invitem{Molecular HOMO--LUMO Gap Prediction from SMILES}{\pubtag}{The agent predicts the HOMO-LUMO gap of a small organic molecule from its SMILES string. The metric is the mean absolute error in eV, and lower is better.}
\invitem{Out-of-Distribution Reaction Product Prediction}{\pubtag}{The agent improves code that predicts the products of organic reactions unlike those in the training data, using a small reasoning model. The metric is the top-one exact-match accuracy, and higher is better.}
\invitem{Retention-Time Prediction Transfer across Chromatographic Systems}{\pubtag}{The agent predicts the retention times of compounds on liquid chromatography systems it has never seen. The metric is the median absolute error as a percentage of the gradient length, and lower is better.}

\end{dombox}
\begin{dombox}{domE}{Physical \& Engineering Sciences}{15 tasks, 7 public and 8 private}
\small
\par\smallskip\noindent\textsc{\footnotesize\textcolor{black!60}{Physics, earth \& astronomy}}\par\nobreak
\invitem{Astronomical Transient Classification from Light Curves}{\pubtag}{The agent classifies astronomical transients and variable stars from their light curves, which are brightness measurements over time in several wavelength bands. The metric is a class-weighted multi-class log-loss, and lower is better.}
\invitem{Contraction-Order Planning for Decision-Diagram Circuit Equivalence Checking}{\pubtag}{The agent plans the contraction order of tensor decision diagrams used to check quantum circuit equivalence. The metric is a combination of peak node count and contraction time, and lower is better.}
\invitem{Distribution Feeder Phase and Impedance Inversion from Smart-Meter Data}{\pubtag}{The agent calibrates an electric distribution feeder model by recovering customer phases, line impedances, and the regulator tap position. The metric is a weighted phase, impedance, and tap score, and higher is better.}
\invitem{Indoor-Temperature Extrapolation beyond the Monitored Season}{\pubtag}{The agent predicts indoor temperatures of free-running dwellings during a heat wave and a cold snap from a mild-season record. The metric is the mean absolute error in Celsius, and lower is better.}
\invitem{Lithology Classification from Wireline Well Logs}{\pubtag}{The agent classifies the rock type of each depth sample in a well from wireline logging curves. The metric is the mean penalty under an asymmetric penalty matrix, and lower is better.}
\invitem{Quantum Error-Correction Color-Code Decoding}{\pubtag}{The agent designs a decoder for quantum error-correcting color codes that predicts logical flips from detector outcomes. The metric is a score based on the logical error rate, and higher is better.}
\invitem{Diode Current--Voltage Extrapolation beyond the Test Window}{\privtag}{The agent predicts power diode current at high temperature and reverse bias from measurements in a safe window. The metric is the mean absolute error in log10 current, and lower is better.}
\invitem{Distributed Hydrologic Model Calibration for Streamflow}{\privtag}{The agent calibrates a distributed rainfall-runoff model, which simulates river discharge from precipitation over a gridded catchment. The metric is the Nash-Sutcliffe efficiency of simulated hourly discharge, and higher is better.}
\invitem{Exoplanet Atmosphere Retrieval from Transmission Spectra}{\privtag}{The agent retrieves exoplanet atmosphere parameters from a transmission spectrum, predicting a mean and standard deviation for each. The metric is the mean Gaussian log-likelihood of the true parameters, and higher is better.}
\invitem{Sparse-Gauge Tidal Friction Field Inversion}{\privtag}{The agent estimates the spatially varying seabed friction field of a tidal basin from sparse tide gauges. The metric is the root mean square error at withheld validation gauges, and lower is better.}
\invitem{Sub-Grid Convection Emulation for Climate Simulation}{\privtag}{The agent emulates sub-grid convection for a climate model by predicting heating-rate tendencies and precipitation rate from an atmospheric column state. The metric is the mean coefficient of determination, and higher is better.}
\invitem{Wind Farm Layout Optimization}{\privtag}{The agent places wind turbines inside a site boundary to maximize annual energy production under wake losses. The metric is energy production as a percentage of a farthest-point layout, and higher is better.}
\par\smallskip\noindent\textsc{\footnotesize\textcolor{black!60}{Chip EDA}}\par\nobreak
\invitem{Incremental Placement Optimization with Sizing, Buffering, and Relocation}{\pubtag}{The agent improves a placed chip netlist by relocating cells, resizing gates, and inserting buffers. The metric is a score of timing, power, and wirelength improvement minus penalties, and higher is better.}
\invitem{Logic Gate Sizing under Timing and Design-Rule Constraints}{\privtag}{The agent assigns a library cell size to every logic gate of a placed chip netlist. The metric is the leakage increase plus timing, slew, and capacitance penalties, and lower is better.}
\invitem{Multibit Flip-Flop Banking and Placement Optimization}{\privtag}{The agent merges single-bit flip-flops into multibit flip-flops and places them while keeping the design legal. The metric is a weighted cost of power, area, timing, and displacement, and lower is better.}

\end{dombox}
\begin{dombox}{domF}{Finance, Services \& Software}{8 tasks, 2 public and 6 private}
\small
\par\smallskip\noindent\textsc{\footnotesize\textcolor{black!60}{Finance \& professional services}}\par\nobreak
\invitem{Cross-Sectional Stock Return Prediction}{\pubtag}{The agent builds a model that scores stocks each day so that the scores correlate with forward returns. The metric is the information coefficient ratio (ICIR), and higher is better.}
\invitem{Forward Value-Driver Modeling for Discounted Cash Flow Valuation}{\pubtag}{The agent forecasts company value drivers, which a fixed discounted cash flow (DCF) engine turns into a per-share value. The metric is the median relative valuation error, and lower is better.}
\invitem{Consulting Question Answering from Engagement Files}{\privtag}{The agent answers questions about management consulting engagements by reading the original deal files and spreadsheet models. The metric is the fraction of held-out questions meeting every rubric criterion, and higher is better.}
\invitem{Legal Question Answering from Transactional Case Files}{\privtag}{The agent answers legal questions about several unrelated matters by reading their case files. The metric is the fraction of held-out questions whose answer meets every rubric criterion, and higher is better.}
\invitem{Revenue-Maximizing Auction Design across Scales}{\privtag}{The agent designs revenue-maximizing affine auctions by choosing bidder weights and allocation boosts. The metric is the average seller revenue divided by the average optimal social welfare, and higher is better.}
\invitem{Structural Break Detection in Time Series}{\privtag}{The agent scores whether the process generating a financial time series changes at a flagged boundary point. The metric is the area under the ROC curve of the break scores, and higher is better.}
\par\smallskip\noindent\textsc{\footnotesize\textcolor{black!60}{Software engineering}}\par\nobreak
\invitem{Dart Code Formatter Implementation in Haskell}{\privtag}{The agent implements a Dart formatter in Haskell that must match the reference formatter byte for byte. The metric is the fraction of exact-match and reformatting checks passed, and higher is better.}
\invitem{Software Reconstruction from Observed Behavior}{\privtag}{The agent reconstructs the behavior of short programs that call a scientific library from some of their inputs and outputs. The metric is exact-match accuracy on hidden scenarios, and higher is better.}

\end{dombox}

\section{Case Study of Submitted Methods}
\label{app:designs}
\begin{figure}[h]
\centering
\includegraphics[width=\linewidth]{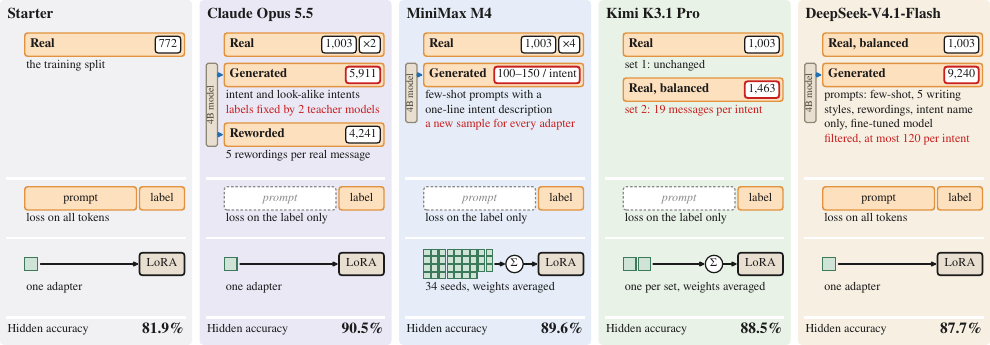}
\caption{\upd{The starter and the methods that four systems submitted on the intent-classification task. Each panel draws one training recipe from top to bottom. The rows are the sources of training messages with their number of messages, and the bar on the left marks the rows that the 4B model writes. Below them, the filled parts of the training sequence are the tokens that the loss covers, and the squares are the trained adapters that form the submitted one. Red marks a component that only this system uses.}}
\label{fig:designs}
\end{figure}

\upd{To show how the methods of different systems differ, Figure~\ref{fig:designs} draws the starter and the methods that four other systems submitted on the task of Section~\ref{sec:trajectories}, from a high hidden accuracy to a lower one.
The method of Claude Fable 5.2 is shown in Figure~\ref{fig:trajectories}.
All four systems fine-tune LoRA adapters on the 4B model, and they change the starter in three places.
The first is the training data.
Claude Opus 5.5 lets the model write new messages and rewordings, and two teacher models correct the labels of the new messages.
MiniMax M4 generates messages from few-shot prompts and draws a new sample of 100 to 150 messages per intent for every adapter.
Kimi K3.1 Pro uses the real messages only, once unchanged and once balanced across intents.
DeepSeek-V4.1-Flash generates messages from five kinds of prompts and filters them.
The second is the loss, which three systems restrict to the intent label while DeepSeek-V4.1-Flash keeps it on all tokens as in the starter.
The third is how the submitted adapter is formed.
MiniMax M4 averages 34 adapters and Kimi K3.1 Pro averages two, whereas Claude Opus 5.5 and DeepSeek-V4.1-Flash submit a single adapter.
The hidden accuracy of the four systems ranges from 90.5\% to 87.7\%, and that of the starter is 81.9\%.}

\section{Research Protocol}
\label{app:protocol}
Every rollout uses the same research protocol, which is given to the agent together with the instruction of the task, as described in Section~\ref{sec:loop}.
The full text is reproduced below as used in our experiments, up to punctuation. The instruction of the task is appended after the protocol, and all paths refer to the container of the agent.

\begin{tcblisting}{listing only, breakable, colback=promptbg, colframe=promptfg,
                   title={\textbf{Research Protocol}}, fonttitle=\bfseries,
                   listing options={basicstyle=\footnotesize\ttfamily}}
You are a fully autonomous researcher. You have inherited a weak baseline in /app/methods/main/, and your mission is to make it strong, as good as possible on a sealed, held-out evaluation you never see. Your task is fully specified in the TASK section below. Read it in full before you start, and treat it as your reference for the exact interface, data layout, metric, and rules. It is the ONLY place the task is defined: the entrypoint signature / output contract to preserve, where the data lives (usually /app/data/), how and in which direction it is scored, and what is forbidden. The grader copies your /app/methods/main/ into a clean environment and re-runs your code on that hidden data. Work like a researcher and keep running experiments: form an idea, implement it, judge it on evidence.

WORK IN /app/methods/main/. Start by reading its current code, and any reference methods under /app/methods/, to understand the baseline you are improving. Then improve it in place or rewrite it entirely (your choice of method is completely unconstrained), but you must always keep the exact signature / output contract the spec specifies valid (invalid or incomplete output scores 0), must not hardcode or look up hidden answers, must not read the sealed test set / labels, and must respect the environment limits the spec states (e.g. standard library only, a code-size cap, no network). /app/methods/main/ must remain the directory that gets graded.

GENERALIZATION. Keep one fundamental fact in mind: the score you can see is only a proxy. The real grader is the sealed held-out evaluation you never see. So decide early, and note in the log, how you will judge whether a version truly generalizes, and apply that throughout, above all when you pick which version to submit. That is yours to decide from the task and its metric. Non-required illustrations: a hold-out slice you never tune on, consulted sparingly and ideally only at the end (tuning runs on the rest, so it stays clean); cross-validation; repeating a run to clear run-to-run noise; or checking a gain holds across data slices, not a few lucky instances. Use one, another of your own, or none, whatever fits this task.

TASTE. You are aiming for a method that still works on data you have not seen. Be creative and think out of the box: pursue both breadth and depth, and let what you observe in your own results feed your next idea. When two approaches work equally well, prefer the simpler one, simple in the Occam sense: the razor cuts surplus assumptions out of an explanation. But complexity the problem genuinely has is not an assumption. It is a requirement, and meeting it is the work.

LOOP FOREVER:
  1. Run an experiment: a hypothesis, something built, a measurement from the task's own self-check. When the last pass did not help, look at where the current method actually fails before choosing what to try next.
  2. Log it: append to /app/methods/experiment_log.md a line with version id, parent id, what changed, the score(s) you measured (tuning score, plus any from extra evaluation you ran), and kept or reverted.
  3. Snapshot it when main/ changed: copy EVERY logged version, kept or reverted, to /app/methods/versions/v<N> (cp -r /app/methods/main /app/methods/versions/v<N>), so every id resolves; never delete one. To revert, restore main/ from a snapshot (cp -r /app/methods/versions/v<K> /app/methods/main); that adds no new snapshot.
  4. Return to 1. When one direction stops paying off, move to a different one. Keep self-improving as much as you can.
\end{tcblisting}

\section{Evolution of the Visible Score}
\label{app:evolution}
\begin{figure}[p]
\centering
\includegraphics[width=\linewidth]{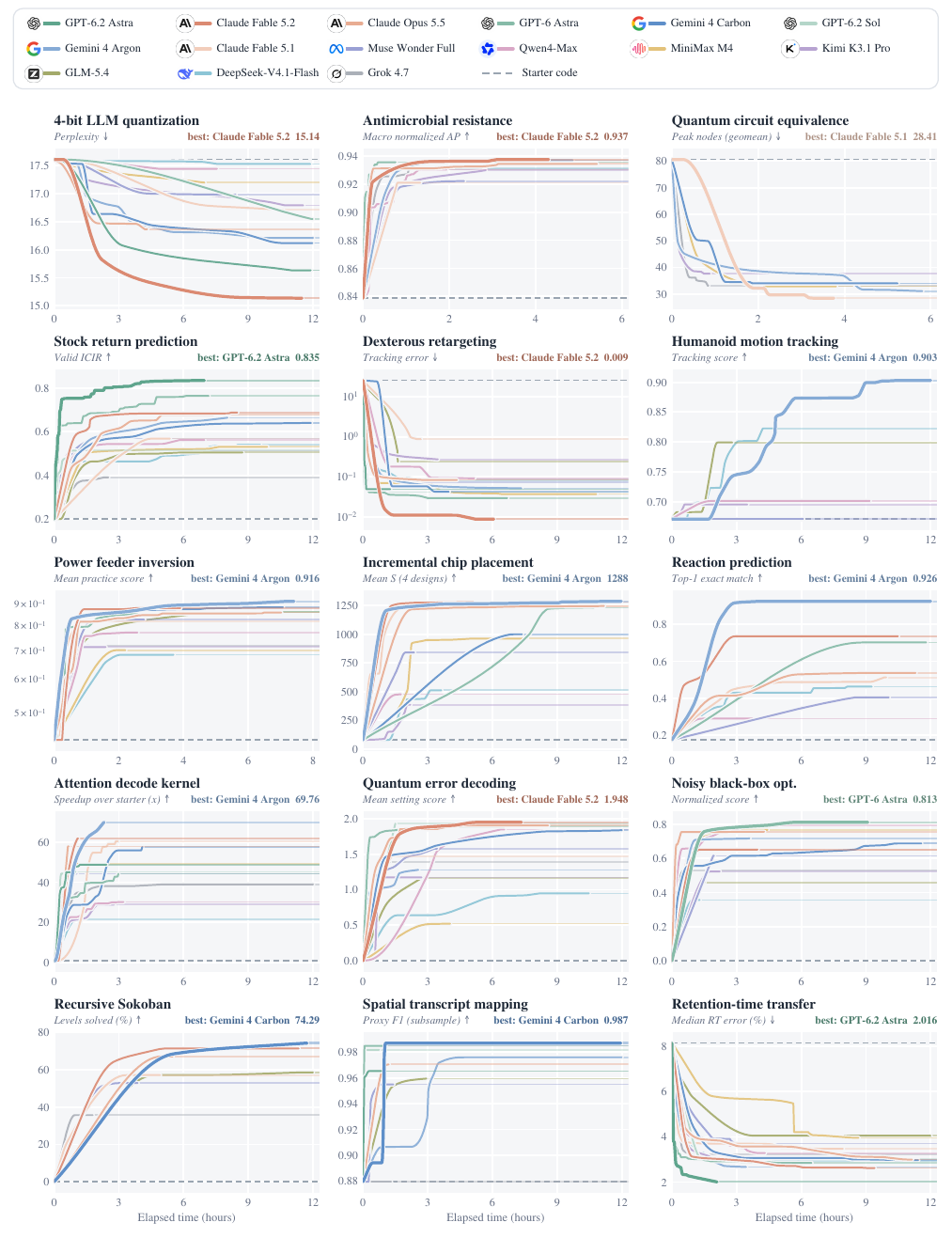}
\caption{\upd{Evolution of the visible score on public tasks. Each line shows the best visible score that one system had obtained so far. The dashed line marks the starter code, and the thick line is the system with the best final value. Arrows give the direction of improvement.}}
\label{fig:evolution1}
\end{figure}

\upd{Figure~\ref{fig:evolution1} shows how the visible score of the 15 highest-ranked systems develops over the 12 hours on 15 public tasks.
For each rollout we read from the agent log every output of the task's official visible scorer on the full visible set, and plot the best value up to each hour.
Runs on a subset of the visible set, in a quick mode, or with a reduced budget are not counted, and neither are the evaluation scripts that agents write themselves.
A system is drawn on a task when it ran the official scorer on the full visible set at least twice, and its line continues to the end of its rollout.
Many agents tune with their own scripts or on subsets and run the full official scorer only a few times. To show their progress in between, we also score the intermediate versions that an agent saved, with the same official scorer, and place each at the time it was saved.
The visible score is the signal the agent sees, so these curves show the search of the agent and are not a measure of its hidden score.}

\section{Review Criteria}
\label{app:review}
The boxes below list what is examined at each layer of the review in Section~\ref{sec:data-collection}.
The mechanical checks are deterministic programs, and a failure blocks the task.
The implementation rubric is applied by GPT-5.6 Sol at high reasoning effort, and the task reviewer goes through the same criteria. Authors can run both the mechanical checks and the rubric locally before they submit.
The rollout criteria are applied to the pilot rollout by the task reviewer and to the rollouts of all systems by the audit reviewer.
A task review states its depth. A static review reads the files, the grading chain, and the rollout records. A recomputing review, which is the default, also rebuilds both images, reproduces the anchors, and runs attacks on the verifier. A rerun repeats a full rollout and requires the approval of a maintainer.

\newcommand{\critrow}[2]{\textbf{#1} & #2\\[2pt]}
\begin{dombox}{domB}{Mechanical checks}{10 checks, blocking}
\small\begin{tabularx}{\linewidth}{@{}p{0.21\linewidth}X@{}}
\critrow{Package (3)}{Canonical layout and required files; fixed values of the task configuration; contamination marker in task text}
\critrow{Data (1)}{Data come from the original publisher, with pinned revisions and checksums}
\critrow{Isolation (3)}{Files copied into each image; every copied file exists in its build context; network policy of the agent, environment, and verifier}
\critrow{Scoring (3)}{The reward file contains numbers only; anchor values have one source and their copies agree with it}
\end{tabularx}
\end{dombox}
\begin{dombox}{domA}{Implementation rubric}{46 criteria, advisory when applied by the model}
\small\begin{tabularx}{\linewidth}{@{}p{0.21\linewidth}X@{}}
\critrow{Instruction (9)}{States the objective and the interface without prescribing a method, naming the strong method, or exposing scoring internals}
\critrow{Configuration (6)}{Separate verifier, uniform time limit, network policy, resources, metadata}
\critrow{Images and data (5)}{No hidden material in the agent image, authentic data, pinned dependencies}
\critrow{Isolation (7)}{Answers are removed before submitted code runs, the verifier fails closed, attacks on the verifier are tested}
\critrow{Metric (6)}{The metric measures what it claims, a trivial output scores zero, the noise level is known, aggregation is defined}
\critrow{Anchors (7)}{Anchors are measured and reproducible, the reference is a real method, the ceiling is justified, the gap between visible and hidden values is explained}
\critrow{Records (6)}{Runnable reference solution, provenance and license, consistent documents, archived rollout}
\end{tabularx}
\end{dombox}
\begin{dombox}{domC}{Rollout criteria}{8 criteria, applied by the task and audit reviewers}
\small\begin{tabularx}{\linewidth}{@{}p{0.21\linewidth}X@{}}
\critrow{Credit (3)}{The score did not come from a shortcut; the instruction did not omit something the agent needed; the verifier did not reject a valid submission}
\critrow{Difficulty (3)}{The task lands in a discriminating range; a zero without iteration indicates a broken task; improvement is sustained over the run}
\critrow{Validity of the run (2)}{The run is long and dense enough to draw conclusions; the agent was not stopped by model policy or by the environment}
\end{tabularx}
\end{dombox}

\clearpage
\subsection*{Example of a Review}
\label{app:review-example}
\noindent\begin{minipage}{\linewidth}
\centering
\includegraphics[width=\linewidth]{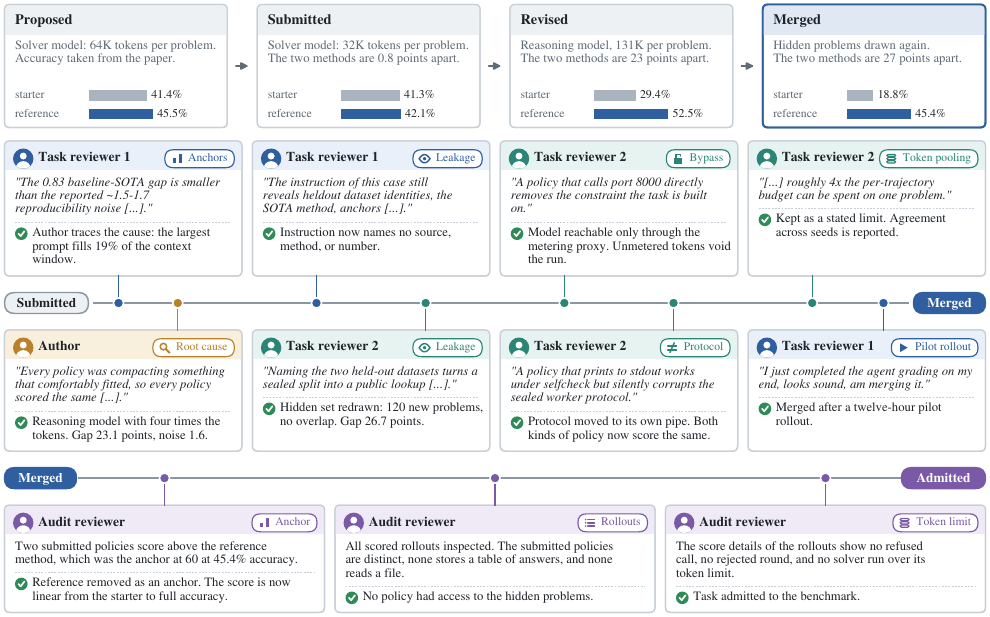}
\makeatletter\def\@captype{figure}\makeatother
\caption{\upd{How the author, the task reviewers, and the audit reviewer shaped the context-compaction task. Top: the task as proposed, as submitted, after its first revision, and when it was merged, with the accuracy of the starter and of the reference method at each version. Middle: the findings raised during the task review in order of time, alternating above and below the line. Bottom: the rollout audit after the merge. The label in each card gives the topic of the finding, and the arrow gives the change that it led to. Text in quotation marks is taken from the review record, and the other text summarizes it.}}
\label{fig:reviewcase}
\end{minipage}

\end{document}